\documentclass[10pt,twocolumn,letterpaper]{article}

\usepackage[pagenumbers]{cvpr}

\usepackage[T1]{fontenc}
\usepackage{titletoc}

\newcommand{\diseases}[1]{113 }

\definecolor{cvprblue}{rgb}{0.21,0.49,0.74}
\usepackage[
    pagebackref,
    breaklinks,
    colorlinks,
    allcolors=cvprblue
]{hyperref}

\def\confName{CVPR}
\def\confYear{2027}

\title{Disease Foundation}

\author{
Pedro R. A. S. Bassi$^{1,2,3}$ \quad
Szymon P{\l}otka$^{4}$ \quad
Wenxuan Li$^{1,2,3}$ \quad
Fabian Ozga$^{4}$ \quad
Ignacy Kolton$^{4}$ \\
Timing Yang$^{1}$ \quad
Feng Wang$^{1}$ \quad
Arkadiusz Sitek$^{2,3}$ \quad
Ulas Bagci$^{5}$ \quad
Jiancheng Yang$^{6}$ \\
Kang Wang$^{7}$ \quad
Yang Yang$^{7}$ \quad
Alan L. Yuille$^{1}$ \quad
Zongwei Zhou$^{1,8,}$\thanks{Correspondence to Zongwei Zhou (\href{mailto:zzhou82@jh.edu}{\textsc{zzhou82@jh.edu}})} \\[2.5mm]
$^{1}$Johns Hopkins University \quad
$^{2}$Harvard Medical School \quad
$^{3}$Massachusetts General Hospital \\
$^{4}$Jagiellonian University \quad
$^{5}$Northwestern University \quad
$^{6}$ELLIS Institute Finland \\
$^{7}$University of California, San Francisco \quad
$^{8}$Johns Hopkins Medicine
}

\begin{document}

\maketitle

\begin{abstract}

Vision-language models (VLMs) for medical imaging are predominantly trained to match images with radiology reports using contrastive learning. However, this objective encourages coarse image-text alignment, while diseases may occupy only a few voxels in a 3D CT scan and a few words in a report. As a result, VLMs often miss diseases. We argue that medical foundation models should instead learn fine-grained disease detection and localization, two core tasks of clinical imaging. We introduce Disease Foundation, a foundation model trained with a new pretraining method that learns disease detection and segmentation directly from radiology reports, without requiring scarce disease segmentation masks. Our new loss functions turn disease descriptions in reports into constraints on disease presence, location, and extent, providing scalable supervision for learning voxel-level alignment between 3D image features and disease language embeddings. Trained on up to 186k 3D CT scans and reports, Disease Foundation surpassed alternative foundation models in disease detection (direct inference) and downstream disease segmentation, classification, and report generation. Disease Foundation surpassed the best alternative foundation model, RADAR (trained on a dataset an order of magnitude bigger than ours), by +6\% average AUC in detecting \diseases\ diseases. These results establish Disease Foundation as a state-of-the-art foundation model for abdominal CT and support report-supervised disease segmentation as an effective alternative to standard contrastive pretraining. Open code \& model weights: \href{https://github.com/MrGiovanni/DiseaseFoundation}{https://github.com/MrGiovanni/DiseaseFoundation}

\end{abstract}

\section{Introduction}

Foundation vision-language models (VLMs) in medical imaging are trained on large datasets and promise to support multiple medical tasks, which previously relied on small-scale specialized datasets \cite{blankemeier2026merlin, zhang2026expert}. Arguably, the most important medical imaging tasks are those that may directly support the clinician’s main task: detecting diseases in medical images \cite{bassi2025radgpt, plotka2026anatomy}. Disease detection is a main reason why patients undergo medical scans. However, disease detection is not the pretraining task of most medical foundation VLMs. Instead, these models are often trained with contrastive language-image pretraining (CLIP-based methods \cite{radford2021learning}): given a set of medical images and a set of radiology reports, the model's task is to find the matching image-report pairs. This task, inherited from general computer vision, has drawbacks in medical imaging: it relies on coarse alignment between whole images and whole reports. However, a disease may represent a few words in a large report, and a few voxels in a 3D image (e.g., a tumor takes as little as 0.0001\% of CT). So, instead of focusing on disease detection, CLIP-based VLMs often focus on irrelevant aspects of the image and radiology report. For instance, flagship medical foundation VLMs from leading AI companies detected less than 10\% of abdominal tumors on CT \cite{bassi2025scaling,bassi2025radgpt}. This illustrates a task misalignment between medical foundation model pretraining and clinically relevant applications.

The naive answer to this misalignment problem would be to use disease classification as the pretraining task for creating medical foundation models. However, disease classification has severe drawbacks. First, a lack of interpretability: a clinician cannot easily check why a classification model made a decision. Second, shortcut learning: model decisions can be based on shortcuts and biases instead of the disease and its attributes, causing the model to fail when tested on external hospitals that lack such biases \cite{bassi2024improving,geirhos2020shortcut}. To address these drawbacks, we could use disease segmentation instead of classification as the pretraining task. Segmentation improves interpretability, by showing clinicians where the disease is. It also reduces shortcut learning, by forcing the model to localize the disease signs \cite{hooper2023case}. \textit{Organ} segmentation was already shown to be a strong pretraining task for medical foundation models, surpassing self-supervised pretraining \cite{li2024well,li2024abdomenatlas,li2026learning}. Additionally, disease segmentation can improve disease detection accuracy beyond CLIP-based and classification-based models, because segmentation's localized supervision is informative and data efficient \cite{bassi2026report,hooper2023case}.  These advantages suggest disease segmentation as a promising pretraining task for medical foundation models.

Disease segmentation directly enforces the clinical goal of disease detection while also enforcing disease localization, which promotes robustness, generalization, and interpretability. However, there is one key challenge: disease segmentation masks are not available at scale, and scale is key for foundation models. For example, creating a single disease segmentation mask can take a radiologist 30 minutes \citep{bassi2025scaling,zhou2025efficient}. Thus, public disease masks are limited: they cover mostly tumors, in a small set of organs \citep{chen2025scaling,li2025pants,li2026cancerverse,bassi2026merlin}. In contrast, radiology reports are available at scale (e.g., over 50,000 public abdominal CT-Report pairs \cite{bassi2026merlin,blankemeier2026merlin,li2026cancerverse}). Therefore, we ask: \textit{can large-scale, report-supervised disease segmentation support the pretraining of medical foundation VLMs?}

To this end, we propose \textbf{Disease Foundation}, a VLM powered by a new pretraining method. To reduce the need for disease segmentation masks, Disease Foundation learns to segment diseases\footnote{We use ``disease'' as a generic term: Disease Foundation is trained to detect and segment any abnormality mentioned in the radiology report.} in a way that matches their descriptions in radiology reports, in terms of the disease presence, location (organ), and extent. It also learns to identify the disease attributes mentioned in the report, such as hypo-attenuation (dark appearance in a CT) or fluid presence. This segmentation-based, report-supervised pretraining method automatically produces voxel-level features aligned to language. The Disease Foundation disease segmentation outputs are summarized into disease presence probabilities by a learnable pooling layer. Reports are only used in training, not inference.


We trained Disease Foundation on up to 186,395 3D CT scans (58.5M image slices) and reports, covering the abdomen, pelvis, and chest. We compared it to leading medical foundation VLMs in disease detection (direct inference), and downstream disease segmentation, classification, and report generation. Our contributions are:
\begin{enumerate}
    \item \textbf{A new vision-language pretraining method.} Disease Foundation turns radiology reports into disease presence, location, and extent constraints for language-aligned disease segmentation pretraining. This method improves data efficiency compared with standard contrastive VLM pretraining: Disease Foundation surpassed public VLMs trained on one order of magnitude more data (up to +6\% AUC, \tableautorefname~\ref{tab:cancerverse_v2_organ_auroc}) and strongly surpassed VLMs trained on the same dataset (+14\% AUC, \tableautorefname~\ref{tab:merlin_plus_organ_auroc}).
    \item \textbf{Aligning voxel-level features with diseases and attributes.} Unlike most medical VLMs, which align image-level or organ-level features with text, Disease Foundation learns high-resolution, language-aligned 3D features. While existing text-prompted segmentation models also learn fine-grained alignment, they largely rely on scarce disease segmentation masks. Instead, Disease Foundation can learn segmentation from reports, enabling larger scale training and better disease detection performance (\tableautorefname~\ref{tab:tumor_seg}).
    \item \textbf{An open, state-of-the-art medical foundation model.} Trained on 186K volumetric CT and reports, evaluated externally on \diseases\ diseases, Disease Foundation established a new public state-of-the-art in open-vocabulary disease detection for abdominal CT, substantially surpassing 7 alternative foundation models on disease detection (\figureautorefname~\ref{fig:radar}).
\end{enumerate}



Disease Foundation provides an alternative to the standard of CLIP-based medical foundation VLMs: it pretrains for disease segmentation from radiology reports. Our objective is not very precise disease delineation, which may be difficult to achieve without segmentation masks to reveal precise disease contours. Instead, by training for general disease segmentation from radiology reports, Disease Foundation can train on large-scale unannotated datasets and directly learn the key clinical task of disease detection. When masks are available for part of the dataset, they can easily be integrated into training as well.

\section{Related Work}
\begin{figure*}
    \centering
    \includegraphics[width=1\textwidth]{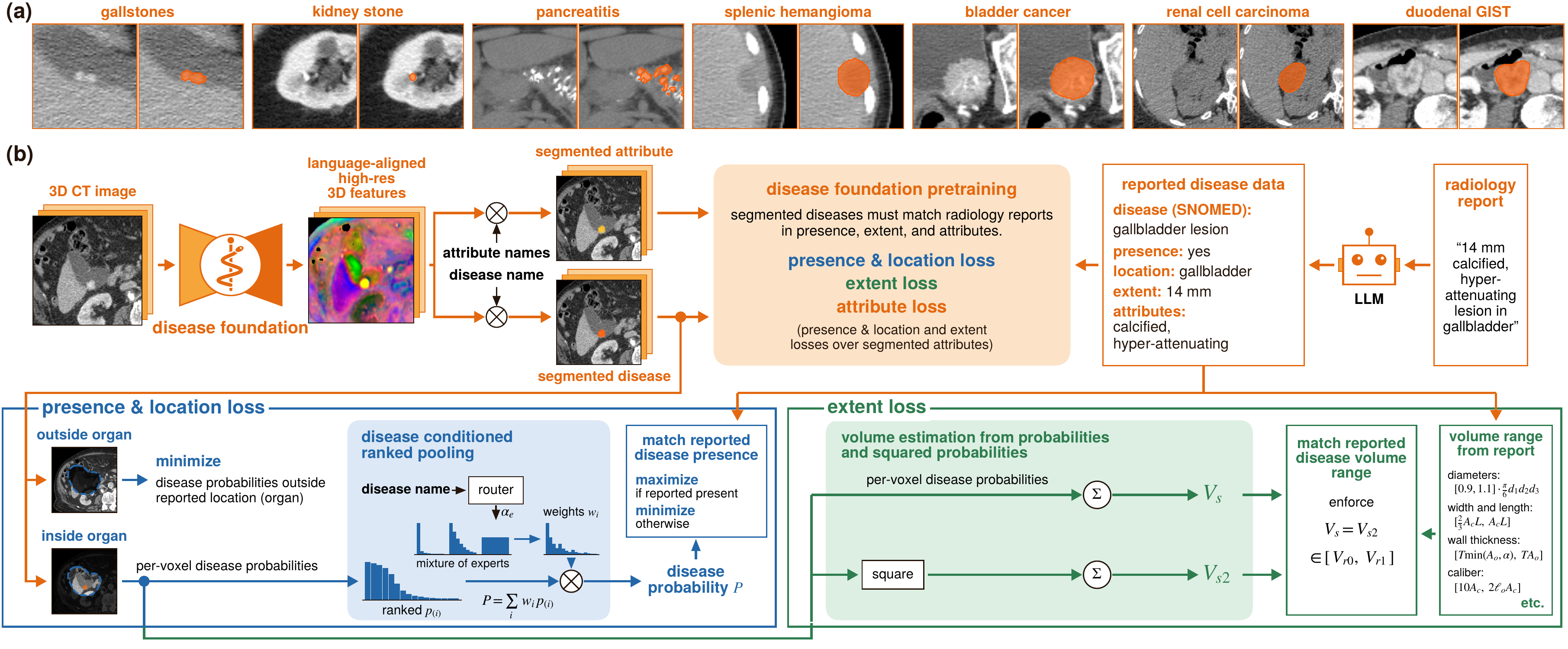}
    \caption{\textbf{Disease Foundation learns disease segmentation and language-aligned features directly from radiology reports.} (a) Examples of diseases segmented by Disease Foundation. (b) \textbf{Method}. Disease Foundation segments diseases and their attributes given language prompts. These segmentation outputs are penalized by new losses to match the disease information in reports: disease presence, location, extent, and attributes. This information is extracted from reports by a zero-shot LLM before training Disease Foundation. \textbf{Our loss functions:} (1) \textit{Presence and location loss} enforces disease segmentation within the reported disease organ. (2) \textit{Extent loss} constrains segmented disease extent to a plausible range estimated from report measurements. The same losses supervise disease attributes.}

    \label{fig:model}
\end{figure*}
Here, we discuss alternative pretraining tasks for medical foundation models.


\noindent
\textbf{Contrastive language-image pretraining (CLIP).} CLIP \cite{radford2021learning} underlies most vision-language foundation models, including medical ones \cite{blankemeier2026merlin,hamamci2024ct2rep,zhao2025towards,shui2025large}. CLIP aligns vision and language embeddings by pulling matching image-text pairs together and pushing unmatched pairs apart. However, CLIP was designed for natural images, which often contain large objects and have short, noisy captions. In contrast, medical images contain small but critical diseases (e.g., tumors), and their reports are long with critical details (e.g., disease location, size, and attributes). CLIP's coarse image-text alignment struggles to link these details in reports to small diseases in images \cite{shui2025large}. Consequently, CLIP-based models often miss small tumors \cite{bassi2025radgpt,bassi2026report} and produce attention maps poorly aligned with diseases \cite{shui2025large}, revealing limitations in disease detection and interpretability.

To mitigate this coarse alignment problem, \textbf{organ-level CLIP} (e.g., RADAR) aligns organ image features with organ descriptions in reports, substantially improving over global CLIP \cite{shui2025large,zhang2026expert}. However, organ-level CLIP is still a contrastive matching objective. It does not directly supervise the model to detect and characterize diseases. In contrast, Disease Foundation extracts disease presence, location, extent, and attributes from reports and its loss functions require the model's disease segmentation output to match this extracted information. Thus, it creates a pretraining objective that is directly aligned with the main clinical need, and improves disease detection performance and data efficiency (Fig. \ref{fig:radar}).


\noindent
\textbf{Text generation.} Besides CLIP, vision-language models are often trained for captioning: from the image, the model writes the radiology report, often with a next token prediction loss \cite{wu2025radfm}. This pretraining task has the same drawback as CLIP: as the disease diagnosis may represent a few words in the report, the model may focus on the easier task of matching the text style of reports, producing reports that look like human-made, match many words in human-made reports, but miss critical diagnoses. Previous studies have shown these models may also miss over 90\% of tumors in CT \cite{bassi2025radgpt}. Even after fine-tuning on a 3D CT tumor question-answering benchmark, VLMs missed many liver and pancreatic lesions \citep{chen2025vision}. A later version of the benchmark found reliable quantitative measurement to be the main bottleneck for VLMs \citep{chen2026deeptumorvqa}.


\noindent
\textbf{Self-supervision without language.} Foundation models can also be created without language, by learning from unlabeled images: restoring transformed images \citep{zhou2019models,zhou2021models}, discovering recurring anatomical patterns \citep{haghighi2020learning,haghighi2021transferable}, reconstructing a whole from its parts \citep{feng2020parts2whole}, or predicting the features of masked images \citep{kondepudi2026health}. Reviews cover self-supervised pretraining for 3D medical images \citep{li2026learning}. However, these models do not leverage the rich disease information in reports, and do not learn disease detection, the key clinical task.

\noindent
\textbf{Segmentation and SAM.} The segmentation of organs was proposed as a foundation model pretraining task \cite{li2024well}. It surpassed self-supervised pretraining, but organ segmentation teaches only anatomy, not disease detection. Unsupervised anomaly detection can flag abnormal images without disease labels, but it neither names nor precisely localizes the disease \citep{xiang2023squid,xiang2024exploiting}. For specific diseases, segmentation models excel at detection \cite{hooper2023case,li2026early}. For example, segmentation models largely surpass classification models and CLIP-based VLMs in tumor detection \cite{bassi2025radgpt,bassi2026report}. Promptable segmentation models (segment anything models, SAM) \citep{yu2026decade} enable the segmentation of more diseases, but spatial prompts (e.g., bounding boxes) may be not adequate for detection. To draw a box, the clinician must first detect the disease. Text-prompted segmentation models (e.g., VoxTell \cite{rokuss2026voxtell}) address this problem and can perform general disease detection. Their limitation is scale: disease masks are scarce.

\noindent
\textbf{Learning segmentation with fewer masks.} Training on synthetic tumors can match training on real masks or reduce the real masks needed \citep{hu2023label,chen2024towards,chen2025scaling}. So far, synthesis has covered tumors in a few organs \citep{chen2024analyzing,lai2024pixel,li2023early}. Weak labels, such as one click and a radius per tumor, cut annotation time by 87\% to 99\% with similar tumor detection \citep{chou2024acquiring}. Image-level labels can also localize diseases, for example by translating an image to a healthy appearance \citep{siddiquee2019learning}. To address the scarcity of masks, Disease Foundation trains disease segmentation from large-scale reports. Learning segmentation from reports was successful in tumor segmentation. Report Supervision (R-Super) \cite{bassi2025learning,bassi2026report,bassi2026rtsuper,bassi2025scaling} demonstrated that reports can supplement or fully substitute masks. Without masks, tumor delineation may be less precise (lower DSC), but detection remains strong: training with many reports (over 100,000) surpassed training with few/medium masks (about 1,000) in tumor detection, achieving state-of-the-art performance \cite{bassi2025scaling}. Reports have also guided tumor synthesis, with text controlling tumor texture and boundary \citep{li2026text}. Expanding beyond tumor detection, Disease Foundation shows reports can supplement or substitute masks in general disease segmentation and enable an alternative large-scale pretraining task for medical Foundation Models. 







\section{Disease Foundation}


\textbf{A vision-language pretraining method} is the core of Disease Foundation. It has new loss functions that enable the model to learn disease segmentation from radiology reports: 
\begin{itemize}
    \item \textit{Presence and location loss}: teaches that, when a disease is reported in an organ, it must be segmented in the organ.
    \item \textit{Extent loss}: teaches that the extent of the segmented disease must match its extent estimated from the report.
    \item \textit{Attribute loss}: teaches the model to identify disease attributes mentioned in the report, such as fluid or bleeding.
\end{itemize}
For each image-report pair, we use all applicable losses: presence and location loss is always applied, extent and attribute losses are applied only if the report contains extents or attributes. When disease segmentation masks exist, Dice and cross-entropy segmentation losses are also used. Training one model on data with different label sets builds on partial-label learning \citep{kang2023label,liu2023clip,liu2023flare}. 

\textbf{High-resolution language-aligned 3D features} are automatically learned, because the Disease Foundation segmentation masks are created by comparing full-resolution 3D features to text embeddings of disease names. Therefore, optimizing disease segmentation automatically optimizes language alignment per-voxel.

\subsection{Report Data Extraction \& Standardization}
\label{sec:llm}


Before training Disease Foundation, we extract the disease presence, location (organ), extent (diameter, volume, caliber, etc), and attributes from radiology reports. This information serves as the labels for our loss functions. For the extraction, we use a zero-shot LLM, Qwen 3.8 35B AWQ \cite{yang2025qwen3}. Its prompts were designed with radiologists. Its outputs were manually evaluated for 345 cases, achieving 94.16\% F1-Score. LLMs have also turned free-text reports into structured labels to train 3D image models \citep{li2026mri2rep}. \textbf{Avoiding false negatives.} A disease or attribute may have many related terms, including synonyms (e.g., cancer and malignant neoplasm), ancestors (broader terms, e.g., cancer antecedes pancreatic cancer), or descendants (narrower terms). The related terms of reported diseases are not penalized by our loss functions. For example, penalizing 'cancer' segmentation when 'malignant neoplasm' is reported could lead to false negatives. To find these related terms, our LLM links extracted diseases and attributes to standardized medical lexicons that mark synonyms, ancestors and descendants: SNOMED \cite{nlm2023snomed} and RadLex \cite{langlotz2006radlex}. The LLM uses an API (BioPortal \cite{vendetti2025bioportal}) to search for the correct SNOMED and RadLex terms for extracted diseases and attributes.

\subsection{Architecture and Language Alignment}


Medical segmentation architectures, encoder-decoder U-Net-like models, are the state-of-the-art in specific disease detection tasks, such as tumor detection \cite{bassi2025learning, hooper2023case, xia2022felix}. They generate high-resolution features, which are ideal for detecting tiny diseases. Skip connections that fuse multiscale features also help to segment objects of varying size \citep{zhou2018unet++,zhou2019unet++}. Therefore, Disease Foundation adopts a U-Net-like encoder-decoder backbone. This decision contrasts with many vision-language model designs, which use encoder-only architectures that output low-resolution features. Here, we used as backbone MedFormer, a transformer CNN hybrid that achieved high performance in previous benchmarks \cite{gao2022medformer, bassi2024touchstone}. 

\textbf{A small prompting layer is important for efficient disease detection.} Open-vocabulary segmentation models often inject text prompts into the model input or deep decoder layers \cite{rokuss2026voxtell}. While suitable for segmentation, this is inefficient for detecting many diseases. Prompting for hundreds of diseases would require running the model or much of its decoder hundreds of times. Instead, our model runs the backbone once and uses a very lightweight text-conditioned prompting layer to convert the backbone output features into segmentation masks. This prompting layer is conditioned on text prompts consisting of disease names, standardized SNOMED CT concepts, and RadLex attributes. The segmentation masks created by the prompting layer are then converted into disease probability scores by another lightweight text-conditioned layer, our disease-conditioned ranked pooling (\S\ref{sec:presence_loss}). To further improve speed, SNOMED prompting can reduce the number of prompts needed during inference. If a parent disease in the SNOMED hierarchy is clearly absent (very low probability), we can skip prompting all diseases under that parent.

\textbf{Prompting layer.} Each text prompt is embedded using a frozen Qwen3-Embedding-8B model and mapped by a small MLP to a $1\times1\times1$ convolution kernel. Applying this kernel to the backbone's 3D features, followed by a sigmoid, produces the prompted disease or attribute segmentation mask. Voxels whose features align with the text prompt receive higher segmentation probabilities. Thus, training the model to segment diseases and attributes encourages language alignment. Earlier CT models generated segmentation heads from CLIP text embeddings of organ and tumor class names, trained with masks \citep{liu2023clip,liu2024universal,zhang2023continual}.

\subsection{Disease Presence and Location Loss}
\label{sec:presence_loss}

An LLM extracts which diseases are reported in each organ. The presence and location loss trains Disease Foundation to segment each disease within the correct organ when the disease is reported present, and to produce an empty segmentation when the disease is not reported. 

To locate organs in the medical image, we use organ segmentation masks. High quality masks can be created for dozens of organs, with public models like Total Segmentator \cite{wasserthal2023totalsegmentator}, Touchstone \cite{bassi2024touchstone}, or AtlasNet \cite{bassi2025radgpt}. We used AtlasNet, a nnU-Net \cite{isensee2021nnunet} trained on the AbdomenAtlas 3 CT dataset \citep{bassi2025radgpt}, which builds on AbdomenAtlas \citep{qu2023annotating,li2024abdomenatlas}. Although these models achieve high performance in organ segmentation, we dilate organ masks (by 2 cm) to compensate for eventual organ segmentation errors \citep{chen2026large,bassi2025label,liu2025shapekit}, and for diseases that extend beyond organ boundaries. 

To avoid the disease being segmented outside the organ where it was reported, the Presence and Location Loss ($\mathcal{L}_{pl}$, Eq.~\ref{eq:loss}) first minimizes per-voxel disease probabilities ($p_v$, the Disease Foundation's disease segmentation output) outside the dilated organ mask $O$, using per-voxel cross-entropy with target 0 ($\mathcal{L}_{\mathrm{bg}}$, Eq.~\ref{eq:lbg}). Then, the loss enforces the disease to be segmented inside the organ. To this end, we pool the per-voxel disease probabilities inside the organ, creating a single disease presence probability $P$. $P$ is maximized when the disease is reported present in the radiology report ($y{=}1$), and minimized when it is not ($y{=}0$), using binary cross-entropy ($\mathcal{L}_{\mathrm{fg}}$, Eq.~\ref{eq:lfg}).
\begin{gather}
\scriptsize
\mathcal{L}_{pl}=\mathcal{L}_{\mathrm{fg}}+\mathcal{L}_{\mathrm{bg}}
\label{eq:loss}\\
\scriptsize
\mathcal{L}_{\mathrm{fg}}=-\big[y\log P+(1-y)\log(1-P)\big]
\label{eq:lfg}\\
\scriptsize
\mathcal{L}_{\mathrm{bg}}=-\frac{1}{|\bar{O}|}\textstyle\sum_{v\in\bar{O}}\log\big(1-p_v\big)
\label{eq:lbg}
\end{gather}

To pool per-voxel disease probabilities $p_v$ into a single presence score $P$, we use a new learnable \textbf{disease conditioned ranked pooling} layer. Standard pooling layers would not be adequate. Average pooling would not be adequate for small diseases: a correctly segmented small tumor inside the organ would have its high probabilities diluted when averaged across all voxels in the organ. Max pooling would avoid this dilution, but the gradients of the presence loss would be restricted to a single voxel inside the organ, leaving all other voxels unsupervised. Additionally, setting $P$ as the disease probability in a single voxel could be noisy. Our disease conditioned ranked pool learns an operation that is between average pool and max pool. It ranks all the per-voxel disease probabilities inside the organ, from maximum to minimum. Then, it calculates the weighted average of these probabilities, using learnable weights normalized to sum 1. If all weights were equal, the operation would be an average pool; if the first weight was one and others zero, it would be a max pool. So, the learnable weights balance between the max and average pool. We make the weights conditioned on the name of the disease being pooled. Therefore, the pooling layer can learn different weight profiles for different diseases. For example, diseases that are more diffuse or take a larger portion of the organ can receive less concentrated pooling (closer to average pool), and smaller diseases can receive more concentrated pooling.

Specifically, the weights of the disease conditioned ranked pool layer are produced by a mixture of $E$ experts, conditioned on the disease name. Each expert $e$ has its own set of pooling weights, $w_i^e$. A router (linear layer $W$ with softmax) mixes the experts' weights according to the disease name embedding $\mathbf{d}$ (Eq.~\ref{eq:pool}). The mixed weights $w_i$ are applied to the per-voxel disease probabilities inside the organ, ranked from largest to smallest, $p_{(1)}\geq\dots\geq p_{(n)}$, producing the pooled disease probability $P$ (Eq.~\ref{eq:pool}) that the loss optimizes (Eq.~\ref{eq:loss}). However, learning one weight per voxel would be impractical, because organs can contain over a million voxels and their sizes vary. Thus, each expert learns a compact set of hierarchical weights $\pi^e_\ell$, from which we compute the per-voxel weights $w_i^e$. The ranked probabilities $p_{(i)}$ are first divided into $G$ consecutive groups of equal size, and each group receives a learned weight $\pi^e_1(i)$. These $G$ weights are normalized with a softmax to sum to one (Eq. \ref{eq:weights}). Each group is then divided again, into $G$ sub-groups, which receive the level-2 weights $\pi^e_2$. The same level-2 weights are applied to every level-2 subgroup. This division repeats for $L$ levels (we use $G{=}16$, $L{=}5$). The final weight $w_i^e$ of a voxel is the product of the weights $\pi^e_\ell(i)$ of all groups that contain it, one per level $\ell$, divided by the number of voxels $m_i$ in its smallest group (Eq.~\ref{eq:weights}). Thus, the final weights $w_i^e$ sum to one and each expert has only $G\times L$ parameters, regardless of the number of voxels in the organ.
\begin{gather}
\scriptsize
P=\textstyle\sum_i w_i\,p_{(i)},\quad w_i=\textstyle\sum_e\alpha_e\,w_i^e
\label{eq:pool}\\
\scriptsize
(\alpha_1,\dots,\alpha_E)=\mathrm{softmax}(W\mathbf{d})
\label{eq:router}\\
\scriptsize
w_i^e=\tfrac{1}{m_i}\textstyle\prod_{\ell=1}^{L}\pi^e_\ell(i),\quad \pi^e_\ell=\mathrm{softmax}(\mathbf{z}^e_\ell)
\label{eq:weights}
\end{gather}




\subsection{Disease Extent Loss}

The Extent Loss teaches Disease Foundation to generate disease segmentation masks that match the reported disease extent. This loss is only applied when the extent is reported. A disease extent can be measured in several ways in radiology reports, which often include: diameters, caliber, wall thickness, length, or volume. For all these reported measurements, we estimate a reported disease volume, $V_r$. Then, we estimate, from the Disease Foundation disease segmentation mask, the segmented disease volume, $V_s$. The Extent Loss optimizes the segmented volume $V_s$ to match the reported volume $V_r$.

To penalize the difference between $V_s$ and $V_r$, we start with the regression formula in \cite{bassi2025learning}, used in tumor detection (Eq. \ref{eq:custom_loss}). It has several desirable characteristics: it is zero (optimal) when the segmented volume $V_s$ matches the reported volume $V_r$; it has strong gradients when the segmented volume is near 0 but the reported volume is not, avoiding false negatives; and empirically enabled easy training convergence. In Eq. \ref{eq:custom_loss}; $E$ is a constant (set to $E=500$ mm$^3$) that improves training stability and ensures that, when $V_r=0$, the loss minimum is at $V_s=0$.
\begin{gather}
\scriptsize
\mathcal{L}_{v}'(V_{s},V_{r}) =
\frac{|V_{s} - V_{r}|}{V_{s} + V_{r} + E}
\label{eq:custom_loss}\\
\scriptsize
\mathcal{L}_{v}(V_{s},V_{r}) =
\left\{
\begin{array}{ll}
\mathcal{L}_{v}'(V_s,V_{r0}), & \text{if } V_s < V_{r0} \\
\mathcal{L}_{v}'(V_s,V_{r1}), & \text{if } V_s > V_{r1} \\
0, & \text{otherwise}
\end{array}
\right.
\label{eq:volume_range_loss}
\end{gather}

\textbf{Reported volume: a tolerance range.} Eq. \ref{eq:custom_loss} was originally used for tumors in the pancreas and kidneys \cite{bassi2025learning}, which are often spherical, especially if small. So, $V_{r}$ was just estimated as an ellipsoid volume from reported diameters. Here, we segment general diseases, which have less certain shapes and volumes. To account for uncertainty, we estimate the reported volume $V_{r}$ as a range $V_{r}\in[V_{r0},V_{r1}]$. We introduce equations to estimate $[V_{r0},V_{r1}]$ for many types of disease measurements in reports: volume, diameters, length, caliber, wall thickness, and their combinations (Appendix \ref{sec:supp_volume_ranges}). When several instances of the disease are present in the organ, we estimate a volume range for each instance and sum them. High-tolerance, pre-defined prior ranges are used for unmeasured diseases. The loss is zero when the segmented volume $V_s$ is in the range $[V_{r0},V_{r1}]$, creating a tolerance margin for volume estimation errors and report errors in disease measurements (Eq. \ref{eq:volume_range_loss}). Our equations enforce a minimum margin of 20\% between $V_{r0}$ and $V_{r1}$, but this margin can grow when volume ranges are less certain.

\textbf{Segmented volume: squared probabilities encourage correct volume.} Usually, to compute a differentiable volume of a disease segmentation output $V_s$, we could just sum its per-voxel probabilities $p_v$ inside the organ $O$ ($V_s$ in Eq. \ref{eq:vol_calculation}). However, optimizing $V_s$ to match the reported volume $V_r$ can then produce an undesired solution: a large cloud of low disease probabilities instead of a clear segmentation. For example, if $V_r=1000$ and $\nu=1$, both 1,000 voxels with disease probability 1 (correct volume) and 10,000 voxels with probability 0.1 (wrong-volume, low-probability cloud) yield $V_s=V_r=1000$. To avoid this, we introduce a second volume estimate, $V_{s2}$, calculated by summing squared disease probabilities $p_v^2$ inside the organ ($V_{s2}$ in Eq. \ref{eq:vol_calculation}). Our Extent Loss optimizes both $V_s$ and $V_{s2}$ toward $V_r$ (Eq. \ref{eq:ext_loss_final}), encouraging a solution close to $V_s=V_{s2}=V_r$. Critically, this solution is possible only when all predicted disease probabilities are binary and the segmented disease volume matches the reported volume (Eq. \ref{eq:binary}). It discourages the low-probability, wrong-volume cloud. For example, if $V_r=1,000$ and $\nu=1$, a model predicting probability 0.1 to 10,000 voxels (wrong volume) gives $V_s=1,000$ but $V_{s2}=100$, whereas assigning probability 1 to 1,000 voxels (correct volume) gives $V_s=V_{s2}=1,000$. 
\begin{gather}
\scriptsize
V_{s} = \nu\sum_{v\in O} p_{v}
\qquad
V_{s2} = \nu\sum_{v\in O} p_{v}^2
\label{eq:vol_calculation}\\
\scriptsize
\mathcal{L}_{ext} =
\mathcal{L}_{v}(V_{s},V_{r})+
\mathcal{L}_{v}(V_{s2},V_{r})
\label{eq:ext_loss_final}\\
\scriptsize
\nu\sum_{v\in O}p_v=\nu\sum_{v\in O}p_v^2=V_r \implies p_{v\in O}\in\{0,1\}
\label{eq:binary}
\end{gather}

\subsection{Attribute Loss}

Disease Foundation segments diseases and attributes. Attributes are radiological terms (mapped to RadLex) describing what a radiologist observes, such as bleeding, fluid, hypoattenuation, or scarring. A disease mask alone does not say which attributes the disease has \citep{gupta2026beyond}. We segment attributes using the same presence \& location and extent losses used for diseases, but applying them to the model segmentation outputs for attributes, and using the attribute presence, location, and extent extracted from reports. A key reason for segmenting attributes is that diseases share attributes (e.g., hypoattenuation can occur in tumors and infarctions). Therefore, learning to detect and segment attributes can support the detection and segmentation of their correlated diseases, especially rare diseases with common attributes. Earlier work is consistent with this: labels of related diseases improved detection of a target disease \citep{kang2023label}, and early tumors looked alike across organs \citep{chen2024towards}.










\subsection{Prompt Ensembling}

Disease Foundation enables text-prompted disease segmentation and detection. For each disease, prompts can include disease names (synonyms), sub-diseases (more specific disease variants, e.g., liver cancer for liver lesion), SNOMED codes, and attributes (RadLex). Different prompts provide different disease detection performances. A simple single-prompt inference strategy is to use the disease's SNOMED code or the disease name most commonly associated with that code in training. A better-performing strategy is prompt ensembling. For each disease, prompt Disease Foundation with its SNOMED code and all names, sub-diseases, and attributes associated with that SNOMED code in training. Then, fit an L2-regularized logistic regression to weight and combine the resulting Disease Foundation detection scores (outputs of the disease-conditioned ranked pooling layer) into a single detection score for the disease.

\begin{figure}[!t]
    \centering
    \includegraphics[width=1\linewidth]{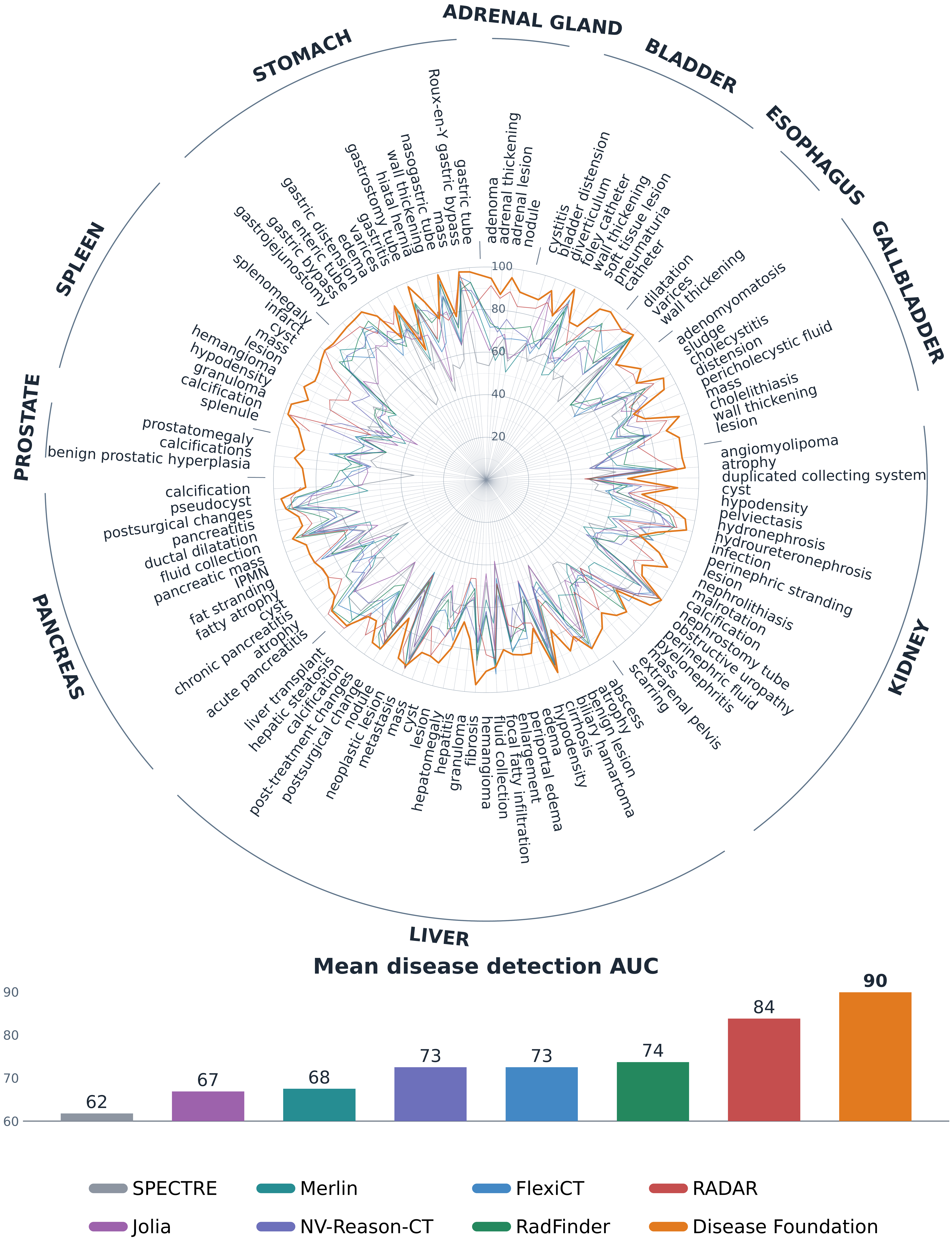}
    \caption{
\textbf{Disease Foundation surpasses 7 medical foundation models on average for the detection of 113 diseases.} Disease detection AUC on the Merlin official test set (external validation for Disease Foundation), as in \tableautorefname~\ref{tab:cancerverse_v2_organ_auroc}. Disease Foundation surpasses all 7 baselines in mean disease detection AUC, achieving 89.9\%, compared with 83.8\% for the second-best model, RADAR, which is trained on 8 times more data. It surpasses RADAR on 91/110 diseases (RADAR does not evaluate prostate diseases). Disease Foundation also surpasses SPECTRE on 112/113 diseases, Merlin on 113/113, Jolia on 109/113, FlexiCT on 106/113, NV-Reason-CT on 111/113, and RadFinder on 107/113. It achieves the highest AUC among all evaluated models on 88/113 diseases.
}
    \label{fig:radar}
\end{figure}

\section{Experiments}



\textbf{Tasks.} \textbf{Direct inference: disease detection.} Since the Disease Foundation pretraining task is disease segmentation, we do not need extra fine-tuning for testing on disease detection. Its disease conditioned ranked pool already pools disease segmentation outputs into scalar disease probability scores that can be used for disease detection. \textbf{Direct inference: disease segmentation and localization} are also evaluated in direct inference. \textbf{Adapted Tasks} (fine-tuning) are also evaluated: segmentation, classification, and report generation. Training details are in the supplementary material. While the main paper focuses on abdominal CT, an extension to chest CT is in Appendix \ref{sec:chest}.

\textbf{Datasets. Disease-Foundation-Set.} For training, we curated 127,496 abdominal CT volumes from 58,258 patients across several US institutions. It mixes private data (California, USA) with the public Merlin dataset (25k CTs \cite{blankemeier2026merlin}). Of these, 79\% are contrast-enhanced (91\% venous, 9\% arterial). We trained Disease Foundation to detect and segment diseases in 10 organs: adrenal glands, bladder, esophagus, gallbladder, kidneys, liver, pancreas, prostate, spleen, and stomach. These organs were selected because radiologists confirmed that the public organ segmentation model (AtlasNet \cite{bassi2025radgpt}) could produce adequate organ masks for them in our dataset. These masks are required for training. \textbf{TestVerse.} For testing, we selected 4,316 CT scans from 3,086 patients in the CancerVerse public dataset \cite{li2026cancerverse}. We mapped diseases to SNOMED CT to standardize synonyms and included all diseases in the 10 organs with at least 35 positive scans, yielding 94 diseases. Negative scans have no report mention of the target disease. Negatives may contain other abnormalities in the same organ, making the dataset more challenging. Although curated for cancer, CancerVerse also includes over 8,000 patients without cancer but with other diseases. Disease-Foundation-Set and CancerVerse are from different continents, enabling out-of-distribution evaluation. \textbf{Disease-Foundation-Set-XL} is an extended training set, with 186,395 CTs and reports. In relation to Disease-Foundation-Set, it excludes Merlin, but keeps the private CTs (California) and adds CancerVerse \cite{li2026cancerverse}, CT-RATE \cite{hamamci2026generalist}, and RexGroundingCT \cite{baharoon2025rexgroundingct}. Because it includes the CancerVerse CTs that form TestVerse, we externally validate Disease Foundation trained on Disease-Foundation-Set-XL only on the Merlin official test set. \textbf{Benchmarking on public data.} We also trained Disease Foundation and alternative VLMs on the full CancerVerse dataset plus the Merlin Plus \cite{bassi2026merlin} training set, totaling 40,073 abdominal CT scans from 25,992 patients. All models were evaluated on the official Merlin Plus test set (1,174 CT scans from 921 patients). Tumor segmentation masks exist in CancerVerse, Merlin Plus, and Disease-Foundation-Set (1,420). We used them when training on these datasets. However, masks do not include other diseases, and do not include most of the benign tumors. For cases without masks (most), we trained from reports only. 



\subsection{Detection Vs. Public Foundation Models}

\begin{table*}[t]
  \centering
  \tiny
  \setlength{\tabcolsep}{2pt}
  \caption{\textbf{On the detection of up to \diseases\ diseases, Disease Foundation surpasses public vision-language medical foundation models trained with up to 11 times more data.} Disease Foundation surpassed 7 state-of-the-art medical foundation models in disease detection, including RADAR, which trained on 1.5M CT scans. These models include flagship medical AI models by Stanford, NVIDIA, and Alibaba. The models used their public weights. The table shows disease detection AUC, macro averaged by organ. Models were tested with direct inference on TestVerse, consisting of 4,316 CT scans from the public CancerVerse dataset \cite{li2026cancerverse}, and on the Merlin official test set. RADAR was not trained for prostate diseases. This table represents \textit{external validation} for Disease Foundation: on TestVerse we tested Disease Foundation trained on Disease-Foundation-Set, and on Merlin we tested Disease Foundation trained on Disease-Foundation-Set-XL. Some alternative models were trained on CancerVerse or Merlin, which makes their results not external validation (an unfair advantage for them): Merlin, SPECTRE, Jolia, FlexiCT, and RadFinder were trained on Merlin, NV-Reason-CT trained on CancerVerse. Disease selection: Disease foundation trains for open-vocabulary disease detection, but we only evaluate on diseases with at least 20 positives in the test set. Statistical analyses are in Appendix \ref{statistical}. * The mean AUCs for RADAR do not include prostate diseases.}
  \resizebox{\textwidth}{!}{%
  \begin{tabular}{@{}lr*{11}{c}|*{11}{c}@{}}
    \toprule
    & & \multicolumn{11}{c|}{\emph{TestVerse}} & \multicolumn{11}{c}{\emph{Merlin official test}} \\
    Model & Train. CTs & Adr. & Bla. & Eso. & Gal. & Kid. & Liv. & Pan. & Pro. & Spl. & Sto. & Mean & Adr. & Bla. & Eso. & Gal. & Kid. & Liv. & Pan. & Pro. & Spl. & Sto. & Mean \\
    \midrule
    \emph{Test diseases} & & 6 & 8 & 4 & 6 & 12 & 23 & 11 & 6 & 7 & 11 & 94 & 4 & 8 & 3 & 9 & 21 & 27 & 14 & 3 & 10 & 14 & 113 \\
    \midrule
    SPECTRE~\cite{claessens2026scaling} & 230k & 46.0 & 52.2 & 59.2 & 59.6 & 56.3 & 65.5 & 61.2 & 53.2 & 51.8 & 57.0 & 56.2 & 59.7 & 62.3 & 59.9 & 67.1 & 64.9 & 67.3 & 68.6 & 46.9 & 58.4 & 62.5 & 61.8 \\
    Jolia~\cite{khlaut2026jolia} & 74k & 51.8 & 56.6 & 56.4 & 53.8 & 55.9 & 53.7 & 57.9 & 57.5 & 53.1 & 65.9 & 56.2 & 63.6 & 72.5 & 70.9 & 70.2 & 68.9 & 64.1 & 68.4 & 59.6 & 56.3 & 74.9 & 66.9 \\
    Merlin~\cite{blankemeier2026merlin} & 15k & 48.3 & 57.5 & 59.8 & 55.6 & 56.8 & 63.0 & 62.6 & 72.6 & 60.8 & 69.4 & 60.6 & 58.7 & 70.3 & 71.8 & 68.1 & 63.1 & 68.2 & 67.0 & 66.5 & 59.9 & 80.9 & 67.5 \\
    FlexiCT~\cite{li2026universal} & 266k & 58.4 & 62.6 & 75.3 & 58.2 & 59.3 & 70.4 & 65.2 & 75.0 & 59.5 & 68.5 & 65.3 & 69.5 & 75.5 & 81.4 & 70.4 & 71.4 & 72.8 & 76.9 & 64.5 & 61.9 & 80.5 & 72.5 \\
    NV-Reason-CT~\cite{myronenko2026nv} & 86k & 55.4 & 55.9 & 61.6 & 67.2 & 61.7 & 67.4 & 70.1 & 57.9 & 59.4 & 52.6 & 60.9 & 73.4 & 69.5 & 75.6 & 74.7 & 70.8 & 73.4 & 75.9 & 59.6 & 69.9 & 82.4 & 72.5 \\
    RadFinder~\cite{ging2026learning} & 159k & 57.5 & 73.7 & 73.9 & 69.7 & 71.0 & 70.1 & 69.4 & 76.0 & 62.2 & 75.7 & 69.9 & 72.2 & 77.1 & 74.4 & 72.7 & 74.2 & 73.0 & 80.4 & 66.6 & 61.9 & 84.8 & 73.7 \\
    RADAR~\cite{zhang2026expert} & \textbf{1.5M} & 72.8 & 70.4 & 77.7 & 78.8 & \textbf{71.4} & 68.8 & \textbf{76.3} & -- & 81.2 & \textbf{79.1} & 75.2$^{*}$ & 87.2 & 84.6 & \textbf{91.5} & 81.8 & 78.6 & 75.6 & 86.5 & -- & 83.6 & 84.9 & 83.8$^{*}$ \\
    \midrule
    \textbf{Disease Foundation (ours)} & 127k|186k & \textbf{79.7} & \textbf{77.5} & \textbf{81.4} & \textbf{85.5} & \textbf{71.4} & \textbf{71.4} & 73.2 & \textbf{78.6} & \textbf{86.4} & 76.0 & \textbf{78.1} & \textbf{91.8} & \textbf{90.8} & 91.1 & \textbf{88.4} & \textbf{87.5} & \textbf{85.9} & \textbf{90.6} & \textbf{87.9} & \textbf{95.1} & \textbf{90.1} & \textbf{89.9} \\
    \bottomrule
  \end{tabular}}
  \label{tab:cancerverse_v2_organ_auroc}
\end{table*}



\textbf{Disease Foundation surpasses medical foundation models in detecting \diseases\ diseases (\figureautorefname~\ref{fig:radar}, \tableautorefname~\ref{tab:cancerverse_v2_organ_auroc}).} In external validation on TestVerse, Disease Foundation trained on Disease-Foundation-Set (127k CTs) surpassed RADAR \cite{zhang2026expert}, the best-performing baseline, by +3\% AUC despite using 11 times less training data. In external validation on Merlin test, Disease Foundation trained on Disease-Foundation-Set-XL (186k CTs) surpassed RADAR by +6\% AUC. In \tableautorefname~\ref{tab:cancerverse_v2_organ_auroc}, we compared Disease Foundation against public medical foundation models using their released weights (the next section has comparisons of models trained on the same dataset). RADAR improves upon standard CLIP models by aligning organ-level image features with organ descriptions in reports. Disease Foundation aligns voxel-level features with diseases and attributes, providing finer-grained supervision. Its segmentation-based training also uses geometric information from reports, like disease extent, to guide the number of voxels assigned to each disease. These differences may explain why Disease Foundation achieves higher performance with much less training data, suggesting that report-supervised disease segmentation is a data-efficient pretraining task for creating vision-language models.

\textbf{Indeed, ablation studies confirm that our new segmentation-based pretraining task is essential for Disease Foundation's performance (\tableautorefname~\ref{tab:ablations}).} Replacing disease segmentation pretraining with standard disease classification reduces AUC by -24\%. Segmenting attributes (RadLex) and standardized disease codes (SNOMED) is also important: training with disease names alone reduces AUC by -6\%. Finally, our new disease conditioned ranked pooling layer is also important. This layer learns how to pool disease segmentation masks into disease probabilities. Replacing it with max pooling reduces AUC by -18\%, as max pooling over the segmentation mask restricts gradients from our presence and location loss to a single voxel. Replacing it with a classifier over the mask reduces AUC by 7 points. A classifier can more easily overfit to mask shapes, while our ranked pool cannot, since it only sees a vector of ranked per-voxel probabilities.

\begin{table}[t]
  \centering
  \caption{\textbf{Ablations show all components of Disease Foundation contribute to performance, especially segmentation training.} 'No segmentation' removes our extent loss and applies a classification loss to the Disease Foundation encoder output (dropping the decoder). Maxpool and classifier substitute our new disease-conditioned ranked pooling layer by a simple maxpool or a classifier (2 stride-4 convolutions and an MLP), but our losses are kept. 'No attribute' removes attribute prompting (RadLex) and SNOMED prompting from training, prompting instead with disease names only. As \tableautorefname~1, we train on Disease-Foundation-Set and externally test on TestVerse.}
  \setlength{\tabcolsep}{1.5pt}  
  \scriptsize
  \begin{tabular}{@{}lccccccccccc@{}}
    \toprule
    Variant & Adr. & Bla. & Eso. & Gal. & Kid. & Liv. & Pan. & Pro. & Spl. & Sto. & Mean \\
    \emph{Test Diseases} & 6 & 8 & 4 & 6 & 12 & 23 & 11 & 6 & 7 & 11 & 94 \\
    \midrule
    no segmentation & 51 & 52 & 52 & 57 & 51 & 54 & 55 & 57 & 56 & 56 & 54 \\
    maxpool & 70 & 61 & 53 & 55 & 56 & 56 & 57 & 63 & 71 & 54 & 60 \\
    classifier & 79 & 69 & 72 & 80 & 65 & 62 & 71 & 64 & 80 & 71 & 71 \\
    no attribute & 79 & 70 & 72 & 79 & 61 & 61 & 72 & 71 & 81 & 70 & 72 \\
    \midrule
    \textbf{Disease Foundation} & \textbf{80} & \textbf{77} & \textbf{81} & \textbf{85} & \textbf{71} & \textbf{71} & \textbf{73} & \textbf{79} & \textbf{86} & \textbf{76} & \textbf{78} \\
    \bottomrule
  \end{tabular}
  \label{tab:ablations}
\end{table}

\begin{table*}[t]
  \centering
  \caption{\textbf{Disease Foundation surpasses alternative vision-language models trained on the same dataset.} Here, all models were trained on the public Merlin Plus training set plus the whole CancerVerse dataset, and tested on the Merlin Plus official test set. We show disease detection AUC, macro averaged by organ. We evaluate on all diseases with at least 20 positives in the Merlin Plus test set. Since this test set is smaller than TestVerse, the total number of eligible diseases is smaller (36 vs 94). Thus, results are \textbf{not directly comparable to \tableautorefname~\ref{tab:cancerverse_v2_organ_auroc}}: here, Disease Foundation uses less training data, which may reduce performance, but is evaluated on fewer, more common diseases, which may improve performance.}
  \label{tab:merlin_plus_organ_auroc}
  \scriptsize
  \setlength{\tabcolsep}{3.5pt}
  \begin{tabular*}{\textwidth}{@{\extracolsep{\fill}}lrcccccccccc@{}}
    \toprule
    Model & Training CTs & Adrenal & Bladder & Gallbl. & Kidney & Liver & Pancr. & Prost. & Spleen & Stomach & Mean \\
    \midrule
    \emph{Test Diseases} & & 2 & 3 & 3 & 7 & 10 & 4 & 2 & 2 & 3 & 36 \\
    \midrule
    CT-CLIP~\cite{hamamci2024ctclip} & 40k & 54.3 & 58.1 & 52.7 & 53.5 & 56.7 & 57.0 & 67.0 & 51.7 & 58.2 & 56.6 \\
    Merlin~\cite{blankemeier2026merlin} & 40k & 48.5 & 64.9 & 59.7 & 64.0 & 59.7 & 61.8 & 29.9 & 61.1 & 75.1 & 58.3 \\
    SPECTRE~\cite{claessens2026scaling} & 40k & 50.3 & 62.3 & 58.6 & 68.6 & 62.3 & 59.2 & 48.5 & 62.4 & 66.2 & 59.8 \\
    fVLM~\cite{shui2025large} & 40k & 44.9 & 58.8 & 61.5 & 63.2 & 58.7 & 64.6 & 65.6 & 72.5 & 70.5 & 62.3 \\
    HLIP~\cite{zhao2025towards} & 40k & 52.2 & 70.9 & 58.6 & 61.6 & 60.2 & 72.1 & 80.1 & 58.1 & 67.7 & 64.6 \\
    \midrule
    \textbf{Disease Foundation (ours)} & 40k & \textbf{77.2} & \textbf{73.6} & \textbf{79.4} & \textbf{79.4} & \textbf{73.9} & \textbf{73.1} & \textbf{85.6} & \textbf{84.7} & \textbf{80.9} & \textbf{78.6} \\
    \bottomrule
  \end{tabular*}
\end{table*}

\subsection{Detection Vs. Retrained Foundation Models}


\textbf{In a comparison where all models are trained on the same dataset, Disease Foundation surpassed 5 alternative vision-language models (\tableautorefname~\ref{tab:merlin_plus_organ_auroc}).} We trained Disease Foundation and the alternative VLMs on the Merlin Plus training set merged with the CancerVerse dataset, and tested on the Merlin Plus test set. This experiment is reproducible, since all datasets are public \cite{bassi2026merlin,li2026cancerverse}. Disease Foundation surpassed the second-best model, HLIP, by 14\% disease detection AUC. This result enforces our hypothesis that Disease Foundation's pretraining strategy improves data efficiency: in \tableautorefname~\ref{tab:cancerverse_v2_organ_auroc}, it surpassed a model trained on 11 times more data by +3\% AUC, and here it surpasses models trained on the same dataset by +14\% AUC.

\begin{table}[t]
\centering
\caption{\textbf{Disease Foundation surpasses a state-of-the-art text-prompted segment anything model, VoxTell \cite{rokuss2026voxtell}, in tumor segmentation}. Direct inference tumor detection AUC and segmentation (DSC and HIT@10\%, the fraction of tumor-positive cases with DSC $>0.1$) on the tumor masks in TestVerse. Localization only uses tumors because these are the only diseases with segmentation masks in our datasets. Both models were prompted with ``lesion''. For VoxTell, the detection score is the maximum prediction inside the organ mask dilated by 5\,mm. For this experiment, Disease Foundation was trained on Disease-Foundation-Set.}
  \scriptsize
 \setlength{\tabcolsep}{1pt}
  \begin{tabular}{@{}llccccccccccc@{}}
    \toprule
     & & Adr. & Bla. & Eso. & Gal. & Kid. & Liv. & Pan. & Pro. & Spl. & Sto. & Avg. \\
    \midrule
    AUC & VoxTell~\cite{rokuss2026voxtell} & 72 & 69 & 64 & 52 & 68 & 68 & \textbf{77} & 63 & 74 & 62 & 67 \\
     & ours & \textbf{89} & \textbf{77} & \textbf{75} & \textbf{73} & \textbf{85} & \textbf{85} & 73 & \textbf{70} & \textbf{89} & \textbf{65} & \textbf{78} \\
    \midrule
    DSC & VoxTell~\cite{rokuss2026voxtell} & 12 & 13 & 6 & 3 & 34 & \textbf{47} & 29 & \textbf{20} & 19 & 6 & 19 \\
     & ours & \textbf{52} & \textbf{18} & \textbf{15} & \textbf{10} & \textbf{56} & 42 & \textbf{30} & 13 & \textbf{57} & \textbf{8} & \textbf{30} \\
    \midrule
    HIT & VoxTell~\cite{rokuss2026voxtell} & 22 & 28 & 12 & 13 & 60 & 72 & 57 & \textbf{42} & 32 & 15 & 35 \\
    @10\% & ours & \textbf{85} & \textbf{40} & \textbf{31} & \textbf{27} & \textbf{91} & \textbf{78} & \textbf{58} & 34 & \textbf{89} & \textbf{21} & \textbf{55} \\
    \bottomrule
  \end{tabular}
  \label{tab:tumor_seg}
\end{table}

\subsection{Detection \& Segmentation Vs. Text-prompted Segmentation Models}


\textbf{Disease Foundation surpasses a state-of-the-art text-prompted medical segmentation model, VoxTell \cite{rokuss2026voxtell}, in tumor detection and segmentation (\tableautorefname~\ref{tab:tumor_seg}).} Unlike the VLM baselines evaluated previously, VoxTell supports direct segmentation from text prompts, allowing comparison with Disease Foundation without fine-tuning. We evaluate segmentation on tumors (benign and malignant) because tumors are the only diseases with ground-truth segmentation masks in our test set. Disease Foundation surpassed VoxTell by 11\% detection AUC, 11\% segmentation DSC, and 20\% HIT@10\%. \textit{This advantage may come from Disease Foundation's ability to learn segmentation from reports, enabling training on 127k CT scans, while VoxTell and other text-prompted medical segmentation models learn from segmentation masks, which are scarce}.

\begin{figure}[t]
    \centering
    \includegraphics[width=1\linewidth]{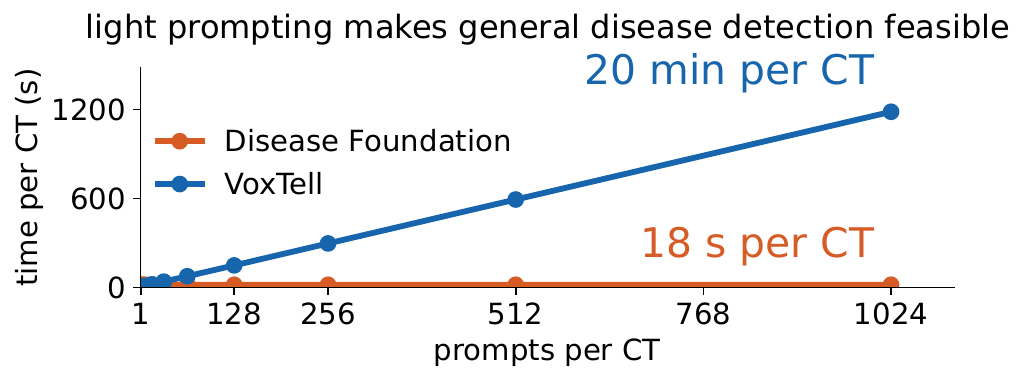}
    \caption{\textbf{Lightweight prompting makes the use of text-prompted segmentation for general disease detection feasible.} Disease Foundation runs its backbone once per CT and reruns only two lightweight layers per disease prompt. Thus, inference time remains between 17 and 18 seconds per CT, whether prompting a single disease or 1,024 diseases per CT. In contrast, VoxTell injects prompts early in the decoder, requiring a full decoder pass per prompt. So, its inference time increases substantially with more prompts. VoxTell is suitable for prompted segmentation, its original goal, but scales poorly to general disease detection. Our speed experiment used FP16, an RTX6000 Ada GPU, and a CT sized 348 × 348 × 436 mm (resolution of 0.68 × 0.68 × 0.5 mm/voxel).}
    \label{fig:infer_time}
\end{figure}

\textbf{Fast prompting is needed for general disease detection.} Although VoxTell could also be evaluated on many other diseases in TestVerse, this would require re-running its decoder for each disease prompt, for each CT. On TestVerse, this means over 400,000 decoder passes, which is not computationally feasible for our academic setting. Disease Foundation runs its backbone once per CT and reruns only two lightweight prompting layers per disease prompt, making large-scale general disease detection from segmentation efficient (Fig. \ref{fig:infer_time}, details on inference time in Appendix \ref{sec:speed}). 

\subsection{Adapted Tasks (Fine-Tuning)}

Experimental details for adapted tasks are in Appendix \ref{sec:adapted_tasks}.

\begin{figure}
    \centering
    \includegraphics[width=1\linewidth]{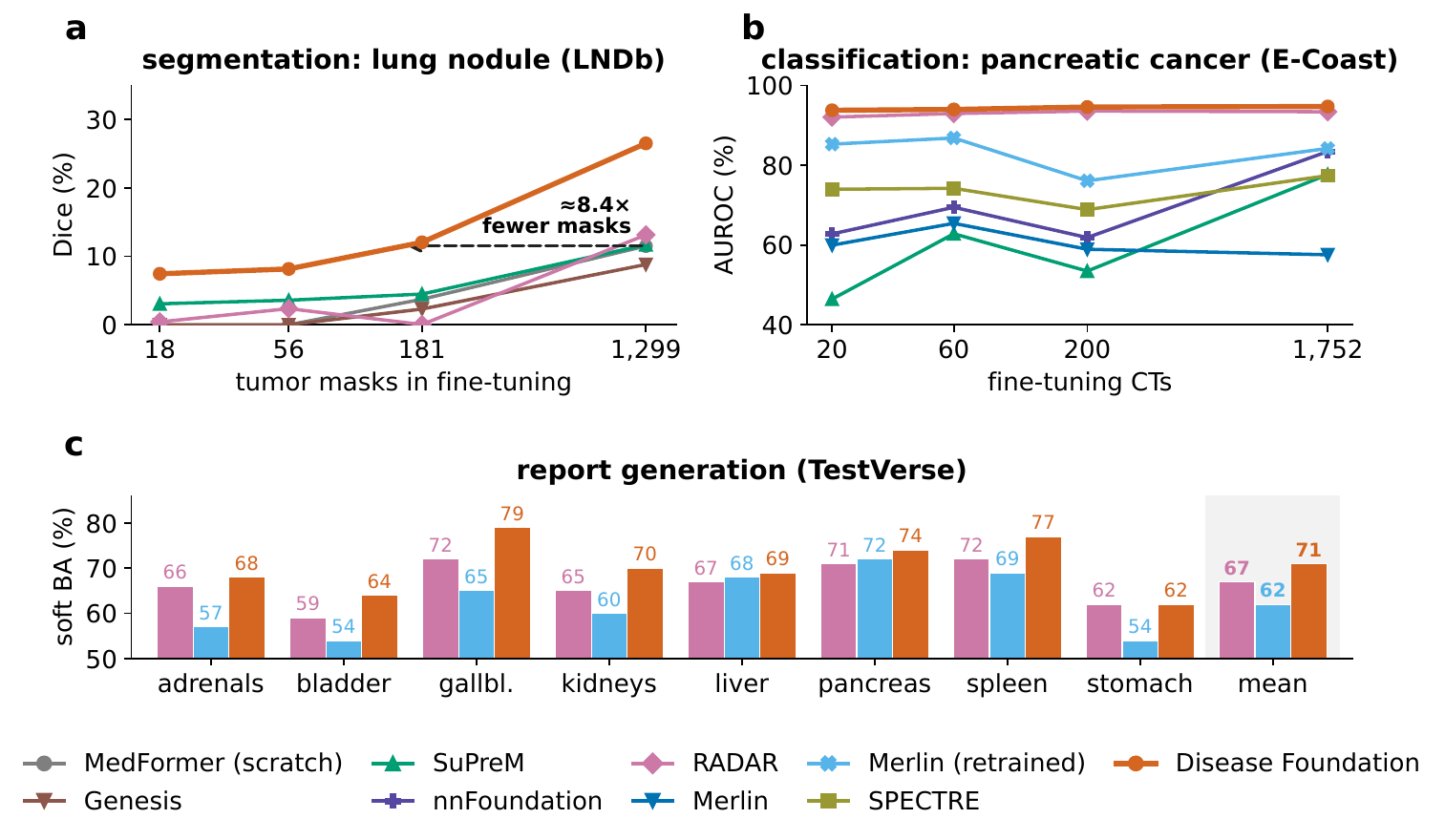}
    \caption{
    \textbf{Disease Foundation surpasses alternative foundation models in downstream segmentation, classification, and report generation.} \textit{(a) Lung nodule segmentation: Disease Foundation required 8.4$\times$ fewer fine-tuning masks to achieve the same Dice score as a model trained from scratch.} Disease Foundation was pre-trained on CT-RATE without disease masks. Models were fine-tuned on ReXGroundingCT and tested on LNDb. \textit{(b) Pancreatic cancer classification: Disease Foundation consistently surpasses alternative foundation models.} It surpassed RADAR by 1--1.8 percentage points in AUC, despite RADAR being pre-trained on 11$\times$ more data. Models were fine-tuned on PANORAMA and tested on E-Coast (Appendix~\ref{sec:adapted_tasks}). \textit{(c) Abdominal CT report generation: Disease Foundation surpassed alternative foundation models in GREEN and balanced accuracy}. We compared to RADAR, the best alternative VLM, and Merlin pre-trained on our Disease-Foundation-Set (like Disease Foundation). We fine-tuned on Disease-Foundation-Set and evaluated externally on TestVerse. Soft balanced accuracy averages disease detection specificity and sensitivity, giving full credit to diseases in the generated report that exactly match those in the radiologist's report and half credit when the generated report describes the disease in more specific or general terms (e.g., liver cancer vs. liver lesion). To calculate disease detection sensitivity and specificity, generated reports and ground-truth reports were compared by an LLM (Appendix~\ref{sec:adapted_tasks}).
    }
    \label{fig:adapted_tasks}
\end{figure}

\textbf{Segmentation: Disease Foundation substantially reduces the need for disease segmentation masks.} Disease segmentation masks are expensive and time-consuming to create and require specialized professionals (e.g., radiologists) \citep{chen2024analyzing,chou2024acquiring}. Disease Foundation required 8 times fewer fine-tuning masks than a model trained from scratch to achieve the same lung nodule segmentation accuracy (Dice score, Fig. \ref{fig:adapted_tasks}). For this experiment, Disease Foundation was extended to chest CT by pre-training on CT-RATE (without disease masks), fine-tuning on ReXGroundingCT, and testing on LNDb. Disease Foundation significantly surpassed Models Genesis \cite{zhou2021models}, SuPreM \cite{li2024well}, nnFoundation \cite{harsy2026nnfoundation}, and RADAR, all fine-tuned on ReXGroundingCT, and nnU-Net trained from scratch on ReXGroundingCT. Appendix Tab.~\ref{tab:down_seg} and Sec.~\ref{sec:adapted_tasks} provide experimental details and additional results for kidney and pancreatic tumor segmentation. In these three segmentation tasks, Disease Foundation significantly surpassed the alternative models, achieving an average Dice score +3.6\% higher than the best alternative, nnFoundation (Tab.~\ref{tab:down_seg}), which was pre-trained on substantially more data (0.5M CT scans). For diseases without masks in pre-training, Disease Foundation may require more than a few fine-tuning masks to achieve high Dice scores (Fig. \ref{fig:adapted_tasks}). However, Disease Foundation consistently surpasses alternative foundation models fine-tuned on the same data, and substantially reduces the number of fine-tuning masks needed to achieve high Dice scores.

\textbf{Classification: Disease Foundation surpasses alternative foundation models in downstream classification.} We evaluated the classification of pancreatic cancer (pancreatic adenocarcinoma or PDAC) against controls (no-PDAC). We fine-tuned on PANORAMA and its few-shot subsets using scan-level labels rather than tumor masks, and tested externally on E-Coast (Appendix~\ref{sec:adapted_tasks}). Disease Foundation surpassed all alternative foundation models fine-tuned on the same PANORAMA dataset: SuPreM, RADAR, Merlin, SPECTRE, and nnFoundation. It surpassed the best alternative, RADAR, by 1 to 1.8\% AUC, despite RADAR being pre-trained on 11$\times$ more data (Fig. \ref{fig:adapted_tasks}). RADAR transferred better to downstream classification than to segmentation. The best performing VLMs substantially surpassed models pre-trained without reports (SuPreM and nnFoundation) in downstream classification. This suggests that learning from reports, which contain medical diagnoses, benefits downstream classification more than learning from images alone.

\textbf{Report generation: Disease Foundation also surpasses alternative foundation models in downstream report generation.} We adapted Disease Foundation, RADAR, and Merlin for report generation by connecting them (frozen) to an LLM (Qwen3-8B), fine-tuned on Disease-Foundation-Set using LoRA. The LLM input includes the image features extracted by the foundation model and a list of the diseases detected by the foundation model (details in Appendix \ref{sec:adapted_tasks}). Disease detection thresholds were calibrated on validation data for two operating points: maximum balanced accuracy or high specificity. On external validation (TestVerse), the Disease Foundation reports achieved the highest mean balanced accuracy for disease detection. Calibrated for maximum balanced accuracy, Disease Foundation surpassed RADAR by +3.4\% and Merlin by +7.8\% in soft balanced accuracy (Fig. \ref{fig:adapted_tasks}), despite RADAR being pre-trained on 11$\times$ more data. Disease Foundation also achieved the highest GREEN score \cite{ostmeier2024green} under both maximum balanced accuracy (0.15 vs. 0.12 for RADAR and 0.14 for Merlin) and high-specificity calibration (0.40 vs. 0.38 and 0.36, respectively). Higher GREEN and balanced accuracy show the Disease Foundation reports have higher diagnostic performance. We intentionally skip standard text generation metrics (e.g., ROUGE, BLEU) as they focus on measuring textual similarity rather than the diagnostic accuracy of generated reports \cite{bassi2025radgpt,ostmeier2024green}.





\section{Conclusion}
\label{sec:conclusion}

Disease Foundation introduces a new pretraining method for vision-language models (VLMs). It differs from CLIP-based training for VLMs (e.g., Merlin and RADAR) and from mask-based training for text-prompted segmentation models (e.g., VoxTell). Disease Foundation surpasses state-of-the-art VLMs in general disease detection in abdominal CTs. It also outperforms alternative models (including VLMs and masked autoencoders like nnFoundation) in downstream classification, segmentation, and report generation. Disease Foundation is efficient, needing only 1 week and 16 RTX6000 GPUs to train (Appendix \ref{sec:speed}), and only a few seconds per CT for inference (Fig. \ref{fig:infer_time}). Importantly, Disease Foundation surpassed foundation models trained on datasets an order of magnitude larger than ours in direct inference for disease detection, and in downstream classification, segmentation, and report generation.

These results highlight the advantages of Disease Foundation's pretraining method. \textbf{First}, unlike usual CLIP-based VLM pretraining, Disease Foundation directly learns disease detection by learning disease segmentation from reports. \textbf{Second}, radiology reports contain spatial information about disease location and extent that usual CLIP-based pretraining does not directly use. Disease Foundation turns this information into spatial training constraints, providing additional supervision without segmentation masks. \textbf{Third}, while usual CLIP-based VLM pretraining aligns image-level or organ-level features with report text, Disease Foundation aligns voxel-level 3D features with diseases and attributes extracted from report text. Although text-prompted segmentation models can also learn voxel-level image-text alignment, they rely on scarce segmentation masks. By learning segmentation from reports, Disease Foundation enables this finer-grained supervision at scale.

\section*{Acknowledgments}

This work was supported by the Lustgarten Foundation for Pancreatic Cancer Research and the National Institutes of Health (NIH) under Award Numbers R01EB039836 and R01EB037669. This research was funded in part by National Science Center, Poland 2025/57/B/ST6/03100. 
We would like to thank the Johns Hopkins Research IT team in \href{https://researchit.jhu.edu/}{IT@JH} for their support and infrastructure resources where some of these analyses were conducted; especially \href{https://researchit.jhu.edu/research-hpc/}{DISCOVERY HPC}. We acknowledge CSC – IT Center for Science, Finland, for providing access to Roihu and LUMI, owned by the EuroHPC Joint Undertaking and hosted by CSC Finland in collaboration with the LUMI consortium.

{
    \small
    \bibliographystyle{ieeenat_fullname}
    \bibliography{zzhou,refs}
}

\clearpage

\appendix
\startcontents[supplement]

\section*{Supplementary Material}
\printcontents[supplement]{}{1}{\setcounter{tocdepth}{2}}

\bigskip



\begin{figure}[!t]
    \centering
    \includegraphics[width=1\linewidth]{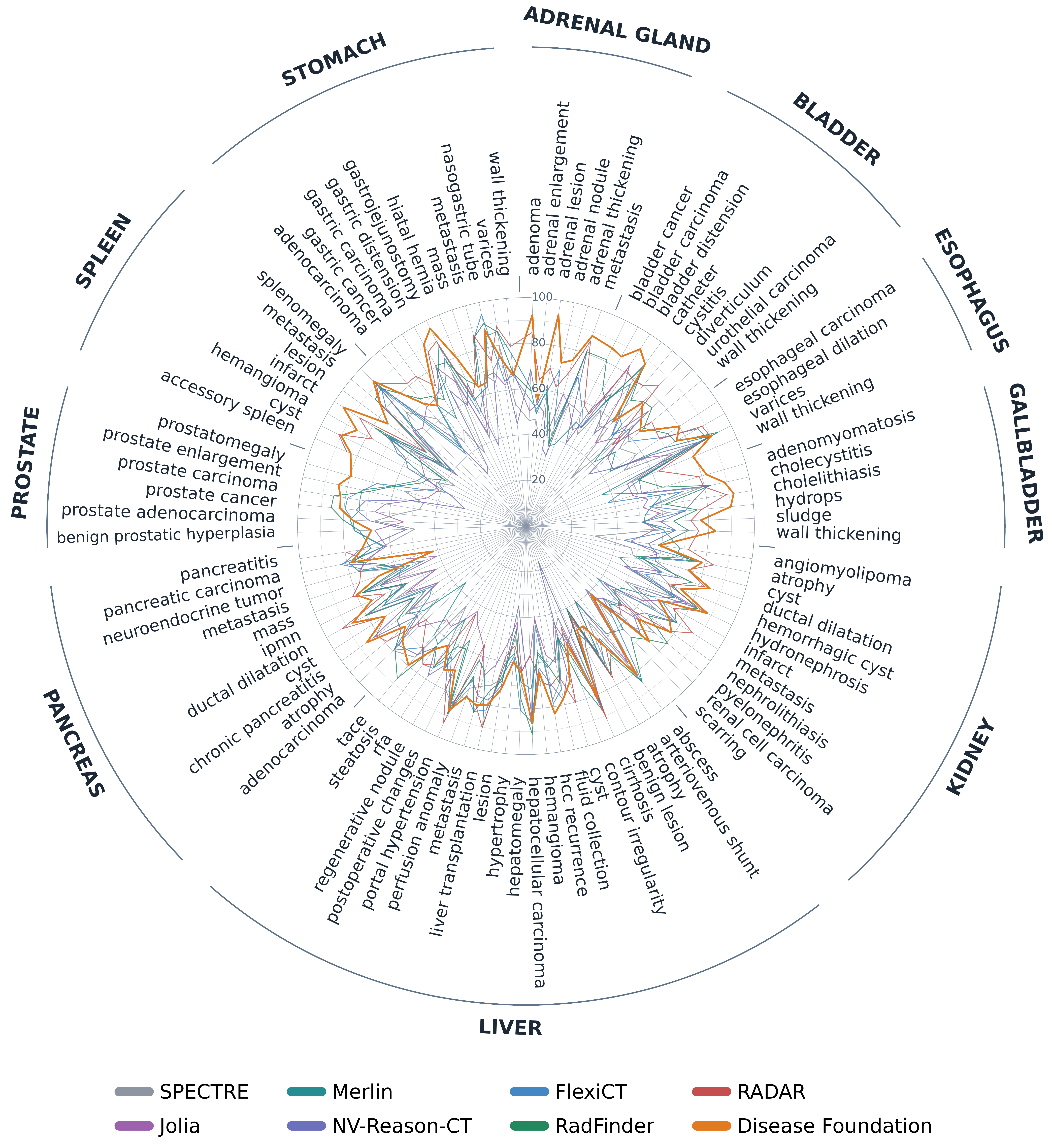}
    \caption{\textbf{TestVerse per-disease results: Disease Foundation surpasses medical foundation models on average for detection of 94 diseases.} Disease detection AUC on TestVerse (external), as \tableautorefname~\ref{tab:cancerverse_v2_organ_auroc}. Disease Foundation surpasses RADAR on 54/88 diseases (RADAR does not evaluate prostate diseases), even though RADAR was trained on over 11 times as many CT scans. It surpasses RadFinder on 58/94 diseases, FlexiCT on 70/94, NV-Reason-CT on 79/94, Merlin on 78/94, Jolia on 86/94, and SPECTRE on 83/94.}
    \label{fig:radar_testverse}
\end{figure}

\section{Expansion to Chest CT}
\label{sec:chest}

\begin{figure}
    \centering
    \includegraphics[width=1\linewidth]{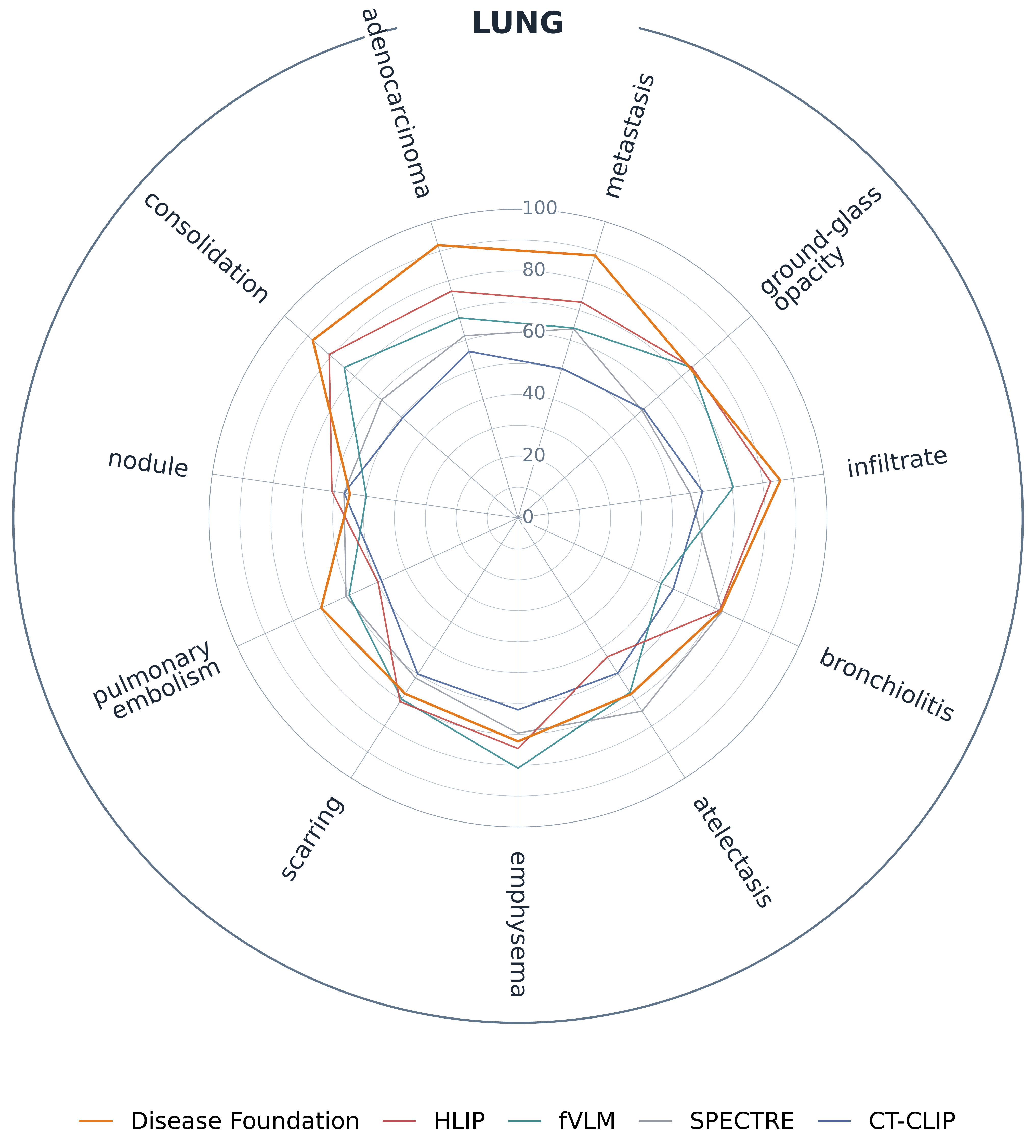}
    \caption{\textbf{Beyond the abdomen: Disease Foundation surpasses medical foundation models on average for lung disease detection.} Disease Foundation achieves a mean AUC of 76\% over 11 lung diseases, compared with 70\% for HLIP, 66\% for fVLM, 63\% for SPECTRE, and 56\% for CT-CLIP. The plot shows lung disease detection AUC on CancerVerse chest CTs (external validation, models trained on CT-RATE). While the main paper focuses on the abdomen, this appendix shows Disease Foundation can also achieve state-of-the-art performance on lung diseases. Disease Foundation surpasses HLIP on 7/11 diseases, fVLM on 8/11, SPECTRE on 8/11, and CT-CLIP on 10/11. Per-disease AUCs, for Disease Foundation/HLIP/fVLM/SPECTRE/CT-CLIP: ground-glass opacity 74/75/74/53/54, metastasis 89/73/64/64/50, adenocarcinoma 92/77/68/61/56, infiltrate 86/83/70/56/60, bronchiolitis 72/72/51/73/55, atelectasis 68/53/67/74/60, emphysema 72/75/81/70/62, scarring 68/71/70/61/60, pulmonary embolism 70/50/60/61/49, nodule 55/61/50/57/57, and consolidation 88/81/74/58/49.}
    \label{fig:auc_chest}
\end{figure}

To demonstrate usefulness beyond abdominal CT, we also pretrained Disease Foundation on chest CT scans for the detection of lung diseases. We pretrained on the CT-RATE dataset (25,692 3D CT scans and reports) \cite{hamamci2026generalist} using only CT scans and reports, without disease masks. For \textit{external validation}, we tested on chest CT scans from CancerVerse. CancerVerse comes from hospitals in Basel (Switzerland) and Medipol (Turkey). As CT-RATE also comes from Medipol, we tested only on the CancerVerse Basel patients, ensuring external validation. We tested on the 3,517 Basel patients whose CT scans contained the entire lungs. We evaluated all lung diseases with at least 30 positive cases in the test set (11 diseases). The positive CT counts are 36 for ground-glass opacity, 215 for metastasis, 39 for adenocarcinoma, 52 for infiltrate, 54 for bronchiolitis, 110 for atelectasis, 117 for emphysema, 64 for scarring, 47 for pulmonary embolism, 228 for nodule, and 45 for consolidation. In calculating disease detection AUC, we included the positives and all possible negatives, including negatives with other diseases. We only excluded from the negative set cases with diseases related to the target disease (positive) as more general versions (SNOMED ancestors) or more specific versions (SNOMED descendants), or cases with a RadLex code associated with at least 10\% of the cases with the target disease.

\textbf{In lung disease detection, Disease Foundation surpassed alternative foundation VLMs (\figureautorefname~\ref{fig:auc_chest}).} In direct inference, we compared Disease Foundation against public VLMs whose pretraining included CT-RATE (in some cases alongside other datasets), using their public weights. Disease Foundation surpassed the second-best model, HLIP, by +5.9 percentage points in mean AUC. Its main advantage was in detecting metastasis (+16 percentage points), adenocarcinoma (+16 percentage points), and pulmonary embolism (+20 percentage points). These are often small, non-diffuse diseases, for which Disease Foundation's high-resolution 3D features and report-based per-voxel supervision may be the most advantageous. However, even for diffuse diseases, such as ground-glass opacity, Disease Foundation achieved competitive performance (-1 percentage point relative to HLIP, surpassing all other models). Disease Foundation was not the worst-performing model for any disease, showing no systematic disadvantage of our approach. Overall, Disease Foundation outperformed HLIP on 7/11 diseases, fVLM on 8/11, SPECTRE on 8/11, and CT-CLIP on 10/11.

\section{Adapted Tasks (Fine-Tuning)}
\label{sec:adapted_tasks}

Here, we provide results of Disease Foundation when fine-tuned for downstream tasks (adapted tasks), while the main paper focused on direct inference. We cover 3 adapted tasks that are critical for medical imaging: segmentation, classification, and report generation. 

We include external validation for all tasks, evaluating on hospitals not seen in pretraining or fine-tuning. External validation better measures generalization, and better avoids rewarding models that overfit to training sets or learn their biases or shortcuts \cite{geirhos2020shortcut,bassi2024improving,chen2026benchx}. For example, pancreas segmentation Dice dropped by about 15 points between two public CT datasets \citep{yao2022unsupervised}. 

We also include few-shot experiments, where models are fine-tuned on few images. These experiments are important especially for segmentation, where creating disease segmentation masks is time consuming \citep{li2025scalemai} and existing public masks are scarce \citep{bassi2025learning}. They also answer an important question: \textit{if we fine-tune Disease Foundation instead of training a segmenter from scratch, do we need much less masks to achieve the same segmentation performance?} \figureautorefname~\ref{fig:few_shot} shows that Disease Foundation pretraining substantially reduced the number of masks needed for fine-tuning.



\subsection{Segmentation}


\begin{table}[t]
\centering\scriptsize
\setlength{\tabcolsep}{2pt}
\caption{\textbf{Disease Foundation improves downstream segmentation.} The table shows Dice score on external validation datasets (not seen in pretraining or fine-tuning). Fine-tuned for segmentation, Disease Foundation segmentation performance surpasses alternative medical foundation models fine-tuned on the same datasets. All models were fine-tuned on KiTS and PANORAMA for abdominal tumor segmentation, and ReXGroundingCT for lung nodule segmentation. The 'scratch' model was trained from scratch on these datasets (its architecture is MedFormer, the same backbone used in Disease Foundation). nnU-Net was also trained from scratch, using its out-of-the-box training recipe. We pretrained Disease Foundation on Disease-Foundation-Set before fine-tuning for pancreatic and kidney lesion segmentation. We pretrained it on CT-RATE before fine-tuning on lung nodules. Models Genesis was pretrained on the same datasets. SuPreM, RADAR, and nnFoundation began with their public pretrained weights before fine-tuning. Disease Foundation, Models Genesis, scratch MedFormer, RADAR and SuPreM used the same fine-tuning schedule: 50 epochs of 1,000 optimizer updates, batch size of 2, and a peak learning rate of 0.0001. Instead, nnFoundation and nnU-Net used their native optimization schedules: 1,000 epochs of 250 updates, batch size 2, and peak learning rates of 0.001 and 0.01, respectively. Thus, nnFoundation and nnU-Net got 5 times more optimizer updates, which may boost their performance.}
\begin{tabular*}{\columnwidth}{@{\extracolsep{\fill}}lccccc@{}}
\toprule
Model & \shortstack{Kidney\\lesion\\(CancerVerse)} & \shortstack{Pancreatic\\lesion\\(CancerVerse)} & \shortstack{Pancreatic\\lesion\\(E-Coast)} & \shortstack{Lung\\nodule\\(LNDb)} & Mean \\
\midrule
scratch & 51.8 & 30.7 & 28.7 & 11.5 & 30.7 \\
Models Genesis & 47.2 & 28.7 & 27.5 & 8.8 & 28.1 \\
SuPreM & 61.0 & 34.2 & 41.1 & 11.7 & 37.0 \\
RADAR & 51.3 & 31.9 & 38.7 & 13.1 & 33.8 \\
nnU-Net & 58.7 & 38.3 & 43.9 & 23.5 & 41.1 \\
nnFoundation & 66.5 & 33.2 & 39.5 & 25.9 & 41.3 \\
\textbf{Disease Foundation} & \textbf{67.5} & \textbf{39.3} & \textbf{46.2} & \textbf{26.5} & \textbf{44.9} \\
\bottomrule
\end{tabular*}
\label{tab:down_seg}
\end{table}

\textbf{Fine-tuning dataset (abdomen).} We selected 2 abdominal CT tumor segmentation datasets: KiTS23 (489 training CTs from the USA) for kidney tumors \cite{heller2023kits21} and PANORAMA (2,238 public training CTs, primarily from the Netherlands) for pancreatic tumors \cite{alves2026artificial}. Models were fine-tuned on the combined KiTS23 and PANORAMA datasets to segment the two tumor types. \textbf{Fine-tuning dataset (chest).} We also performed experiments on fine-tuning for lung nodule segmentation on chest CTs, training on the ReXGroundingCT dataset \cite{baharoon2025rexgroundingct}. \textbf{External validation dataset (abdomen).} We evaluated on TestVerse (CancerVerse subset) cases with tumor masks in these abdominal organs (53 kidney tumors, 90 pancreas tumors). We also validated on E-Coast, a private dataset with 50 CT scans and manually annotated pancreatic tumors (pathology confirmed pancreatic adenocarcinoma). \textbf{External validation dataset (chest).} We externally evaluated on the LNDb dataset (Portugal) \cite{ferreira2024lndb} for lung nodule segmentation. No external validation dataset shares hospitals with pretraining or fine-tuning datasets. \textbf{Few-shot.} We experiment with fine-tuning on the whole fine-tuning datasets, and on randomly selected subsets of these datasets (few-shot). We fine tune all model parameters.

\begin{figure}[t]
    \centering
    \includegraphics[width=1\linewidth]{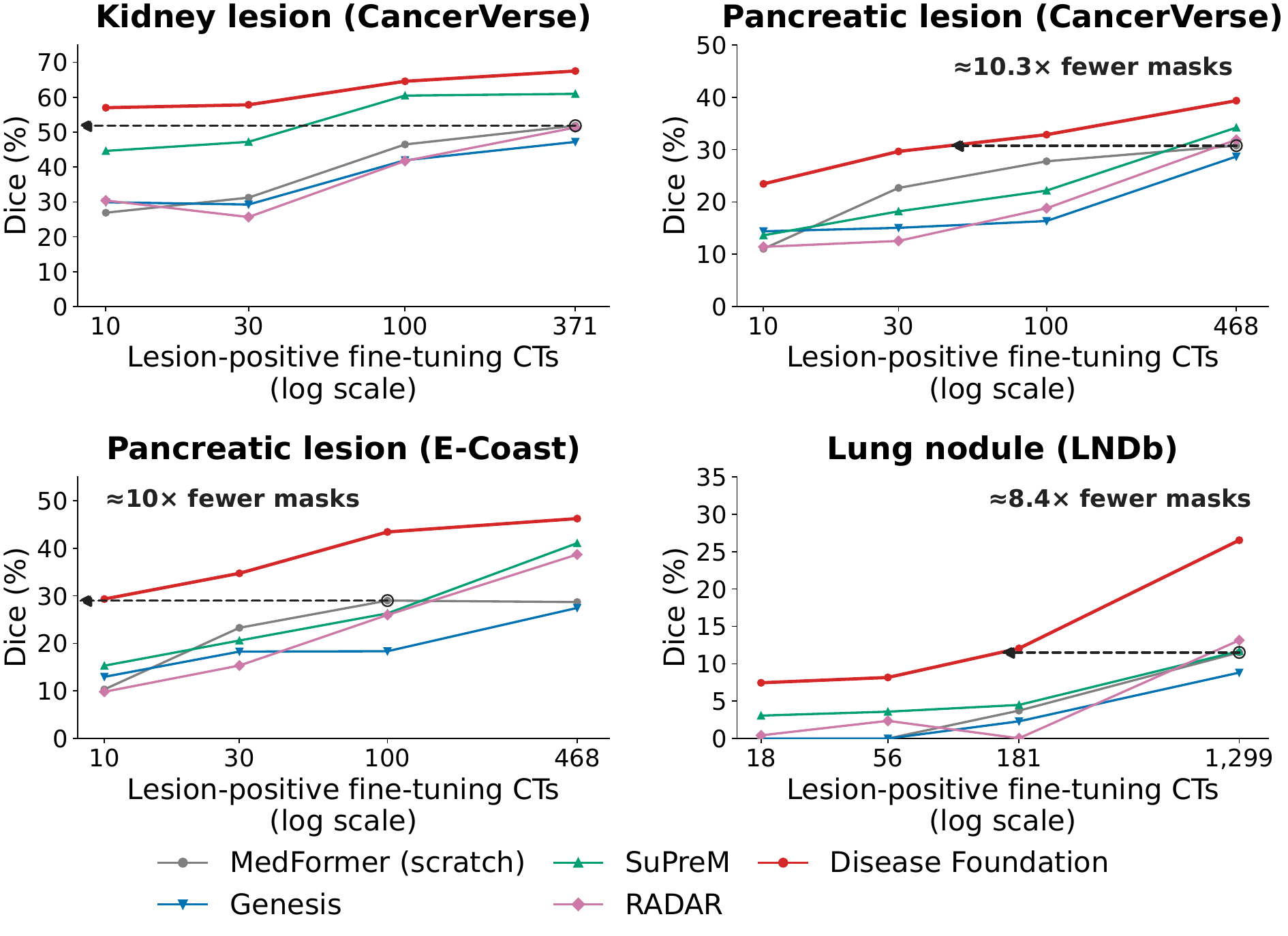}
    \caption{\textbf{Disease Foundation improves segmentation performance and reduces the need for segmentation masks.} We fine-tuned Disease Foundation and alternative foundation models on increasing number of disease masks, and evaluated segmentation performance (Dice) externally. Disease Foundation surpassed alternative models at all mask numbers. Disease foundation needed 8.4 to 10.3 times fewer masks to match the performance of its backbone model (MedFormer) trained from scratch. nnU-Net and nnFoundation are included in the full-data fine-tuning table (\tableautorefname~\ref{tab:down_seg}), but skipped in the few-shot experiments. We trained these 2 models with the standard nnU-Net 1,000 epochs. Repeating the full 1,000-epoch procedure for every few-shot setting would be computationally expensive and might increase the risk of overfitting on these small few-shot training sets.}
    \label{fig:few_shot}
\end{figure}

\textbf{Models.} We compare Disease Foundation to other pre-trained models commonly used to support segmentation fine-tuning: masked auto-encoders (\textbf{Models Genesis} \cite{zhou2019models}, \textbf{nnFoundation} CNN \cite{harsy2026nnfoundation}) and organ segmentation models (\textbf{SuPreM} U-Net \cite{li2024well}). Additionally, we compare to \textbf{RADAR} \cite{zhang2026expert}, the best baseline VLM in our previous experiments (\tableautorefname~\ref{tab:cancerverse_v2_organ_auroc}) and an encoder-decoder design, which is better suited for segmentation fine-tuning. Disease Foundation and Models Genesis were pretrained on our Disease-Foundation-Set (127,496 CT scans from multiple hospitals in the US) for fine-tuning for kidney and pancreatic tumor segmentation, and on CT-RATE for fine-tuning for lung nodule segmentation. RADAR, SuPreM, and nnFoundation use their public weights. RADAR and nnFoundation were pretrained on datasets \textbf{larger} than ours: RADAR was pretrained on 1.5M abdominal CT scans and reports, and nnFoundation on 2M 3D volumes (no reports), including over 0.5M CT scans (multiple anatomical sites). SuPreM was pretrained on AbdomenAtlas \citep{li2024abdomenatlas}. Pretraining SuPreM on Disease-Foundation-Set would not provide major benefits, since the organ masks in Disease-Foundation-Set are created by an organ segmentation model also trained on AbdomenAtlas\footnote{SuPreM was pretrained on AbdomenAtlas 1.1. AtlasNet, the model that generated organ masks for Disease-Foundation-Set, was trained on AbdomenAtlas 3.0. The kidney and pancreas masks in AbdomenAtlas 3.0 are the same as in AbdomenAtlas 1.1. Therefore, the organ masks in Disease-Foundation-Set are already similar to the ones that SuPreM generates. Thus, retraining SuPreM on Disease-Foundation-Set would be similar to training a model on its own outputs, which provides little useful supervision.}. Finally, we also compare Disease Foundation to MedFormer (the architecture backbone behind Disease Foundation) and to the \textbf{nnU-Net} \cite{isensee2021nnunet} trained from \textbf{scratch} on the fine-tuning datasets.

\textbf{Disease Foundation surpassed alternative medical foundation models in downstream segmentation (\tableautorefname~\ref{tab:down_seg}).} Fine-tuned for the segmentation of kidney lesions, pancreatic lesions, and lung nodules, Disease Foundation surpassed the alternative models fine-tuned on the same datasets. After Disease Foundation, nnFoundation achieved the best performance, but it followed a longer fine-tune routine, with 5 times more optimizer steps. Still, Disease Foundation surpassed the nnFoundation by +3.6\% Dice points on average.

\textbf{Disease Foundation needed \(8.4\times\) fewer segmentation masks (or less) to match the best segmentation performance (Dice) achieved by training from scratch (\figureautorefname~\ref{fig:few_shot}).} Learning disease segmentation from reports does not replace learning from masks, but effectively supplements it. With very few fine-tuning masks, Disease Foundation may not match the best Dice achieved by training from scratch on many more masks. For example, training from scratch with 1,299 lung nodule masks achieves better dice than fine-tuning Disease Foundation with 56 masks (\figureautorefname~\ref{fig:few_shot}). Therefore, learning disease segmentation from reports is not a substitute for learning from masks when the objective is very accurate disease delineation and Dice score. However, reports are a strong supplement to masks: fine-tuning Disease Foundation surpassed training from scratch with 8.4 times more masks (\figureautorefname~\ref{fig:few_shot}). For example, fine tuning Disease Foundation on 181 lung nodule masks surpassed training from scratch on 1,299 masks. Therefore, learning disease segmentation from reports substantially reduced the number of masks needed in our experiments. This may substantially reduce the annotation effort required from radiologists. Synthetic tumors are another way to reduce the masks needed \citep{chen2025scaling,li2023early}. Also, fine-tuning Disease Foundation consistently surpassed training from scratch and fine-tuning alternative foundation models, with few or many fine-tuning masks (\figureautorefname~\ref{fig:few_shot}).

\textbf{How well do contrastive vision-language models transfer to segmentation?} RADAR was the best performing alternative vision-language foundation model in disease detection (\tableautorefname~\ref{tab:cancerverse_v2_organ_auroc}), but it performs below Disease Foundation and SuPreM (organ segmentation pretraining) in downstream segmentation (\tableautorefname~\ref{tab:down_seg}). This is notable because SuPreM was pretrained on fewer than 10,000 CT scans, compared with 1.5 million for RADAR. These results suggest that SuPreM's features transfer better to segmentation than RADAR's, despite using much less pretraining data. The result is in line with previous studies, which show that CLIP-based pretraining often does not transfer well to medical segmentation \cite{bassi2025learning}. In contrast, Disease Foundation largely surpassed SuPreM and RADAR. The high transferability of Disease Foundation to downstream segmentation may result from its segmentation-based pretraining, which learns voxel-level features aligned with disease names and attributes.



\subsection{Classification}


\textbf{Fine-tuning dataset.} We selected the PANORAMA dataset for classification fine-tuning. It has a large number of positive and negative scans for pancreatic cancer \cite{alves2026artificial}: 676 positives and 1,562 negatives. Here, we do not use the tumor segmentation masks of PANORAMA, we just use image-level cancer (pancreatic adenocarcinoma or PDAC) vs. no-cancer (no-PDAC) classification labels. \textbf{External validation dataset.} We evaluate on E-Coast, a private dataset with 50 pathology confirmed pancreatic cancer CT (PDAC). Here, we also include 50 no cancer CT scans from the same E-Coast hospital. This hospital is not included in PANORAMA and in any of our pretraining datasets. \textbf{Few-shot.} We fine-tune on the whole PANORAMA dataset, and on few-shot subsets with 10, 30, or 100 cancer CT scans plus 10, 30, or 100 negatives. 


\textbf{Models.} We compare Disease Foundation to public vision-language foundation models for abdominal CT, including \textbf{RADAR}, \textbf{Merlin}, and \textbf{SPECTRE}. We also compare to \textbf{nnFoundation}, a masked autoencoder. Disease Foundation was pretrained on Disease-Foundation-Set (127K CT scans), RADAR was pretrained on 1.5M CT scans, Merlin on 15K CT scans, SPECTRE on 230K CT scans, and nnFoundation on 0.5M CT scans. Since Merlin is the only model pretrained on less CT scans than Disease Foundation, we also include in the comparison a version of Merlin pretrained on Disease-Foundation-Set. Therefore, our comparison is set to show that Disease Foundation can surpass models trained on the same or more data.

\textbf{Disease Foundation surpassed medical foundation models trained on more data in downstream pancreatic cancer classification (\tableautorefname~\ref{tab:classification_pancreatic_tumor_ecoast}).} Disease Foundation achieved the best classification performance in external validation, both with fine-tuning on the entire PANORAMA fine-tuning set, and on its few-shot subsets. It slightly surpassed RADAR by +1 to +1.8\% AUC (but $p$>0.05, \tableautorefname~\ref{tab:main50_paired_statistics}). The results in \tableautorefname~\ref{tab:classification_pancreatic_tumor_ecoast} show that RADAR transferred better to classification than to segmentation (\tableautorefname~\ref{tab:down_seg})\footnote{In downstream segmentation, we only evaluated RADAR, because Merlin and SPECTRE are encoder-only architectures.}. Overall, the best vision-language models dominated the downstream classification results, as Disease Foundation, RADAR and our retrained Merlin substantially surpassed the models pretrained without learning from reports (SuPreM and nnFoundation). This result hints at the importance of learning from reports, which carry medical diagnoses, instead of learning from images alone or images and organ masks.


\begin{table}[t]
\centering\scriptsize
\setlength{\tabcolsep}{2pt}
\caption{\textbf{Disease Foundation surpasses alternative foundation models pretrained on more data on the downstream classification of pancreatic tumors.} The table shows AUC on external validation (E-Coast dataset, 50 pancreatic cancer cases, 50 no cancer cases). Models were fine-tuned on PANORAMA. SuPreM and nnFoundation had all their parameters fine-tuned, since these models are not vision language models, so their features should be less directly usable for disease detection. RADAR, Merlin, SPECTRE and Disease Foundation had a classification head attached to their outputs (\S\ref{sec:training_appendix}), and only this head was fine-tuned, as full fine-tuning did not meaningfully improve hold-out validation performances. All comparison models use their public checkpoints. They were pretrained on more data than Disease Foundation, except for Merlin. So, we also include a version of Merlin pretrained on the same dataset as Disease Foundation (retrained Merlin).}
\begin{tabular*}{\columnwidth}{@{\extracolsep{\fill}}lccccc@{}}
\toprule
Model & \shortstack{Pretraining\\CTs} & 10-shot & 30-shot & 100-shot & Full-data \\
\midrule
SuPreM & 2.1k & 46.4 & 62.8 & 53.5 & 77.7 \\
nnFoundation & 0.5M & 62.8 & 69.4 & 61.9 & 83.4 \\
RADAR & \textbf{1.5M} & 92.0 & 92.9 & 93.6 & 93.4 \\
Merlin & 15k & 60.0 & 65.4 & 58.9 & 57.6 \\
retrained Merlin & 127k & 85.3 & 86.8 & 76.1 & 84.2 \\
SPECTRE & 230k & 74.0 & 74.2 & 68.9 & 77.4 \\
\textbf{Disease Foundation} & 127k & \textbf{93.8} & \textbf{94.0} & \textbf{94.6} & \textbf{94.7} \\
\bottomrule
\end{tabular*}
\label{tab:classification_pancreatic_tumor_ecoast}
\end{table}

\subsection{Report Generation}

\begin{table*}[t]
\centering
\scriptsize
\setlength{\tabcolsep}{1.5pt}
\caption{\textbf{Disease Foundation transfers to report generation.} Report generation with Disease Foundation (DF) surpasses RADAR by +3.4 percentage points of relaxed balanced accuracy in disease detection, even though RADAR is pretrained on over 11 times more data. We perform external validation on TestVerse (4,316 CTs; prostate excluded as RADAR does not cover it). All models use the same report decoder backbone (Qwen3-8B-Base); DF additionally uses learned descriptor tokens. Each decoder receives its own vision encoder's detected diseases, with thresholds calibrated for maximum balanced accuracy. All LLMs were fine-tuned for report generation on Disease-Foundation-Set (LoRA), with their vision encoders frozen. We evaluate 96 diseases using a minimum of 20 positives per side-specific class; cases with historical-only evidence are treated as unknown. Judge metrics cover 4,316 CTs with eligible labels. To evaluate disease detection in generated radiology reports, we use an AI judge. The AI judge (Qwen3.6-35B-A3B) compares each generated report with the radiologist's report and decides, for each disease in the radiologist's report, whether the generated report names it exactly, names a more specific diagnosis (e.g., ``liver cancer'' when the radiologist wrote ``liver lesion''), describes it in more general terms (e.g., ``bladder lesion'' for ``bladder cancer''), or completely misses the disease. Sensitivity: percentage of cases with a disease where the model reported the disease; \emph{strict} counts only exact mentions, \emph{soft} gives half credit (0.5) to more specific or more general mentions, and \emph{relaxed} gives them full credit (1.0). Sen: sensitivity; Spe: specificity; BA: balanced accuracy. Specificity: among the cases whose radiologist's report does not have a disease, the percentage whose generated report does not claim it. Cases with a closely related disease (SNOMED ascendant or descendant, e.g. liver cancer for liver lesion), are excluded from the specificity calculation. Balanced accuracy (BA): mean of sensitivity and specificity. Within each organ, sensitivity and specificity are support-weighted averages over its diseases (each disease weighted by its number of cases with the disease for sensitivity, and without it for specificity); Mean is the simple average over organs. Values in \%; bold marks the best rounded balanced accuracy for each organ.}
\label{tab:reportgen_judge}
\begin{tabular*}{\textwidth}{@{\extracolsep{\fill}}l*{28}{c}@{}}
\toprule
 & & \multicolumn{3}{c}{Adrenals} & \multicolumn{3}{c}{Bladder} & \multicolumn{3}{c}{Gallbl.} & \multicolumn{3}{c}{Kidneys} & \multicolumn{3}{c}{Liver} & \multicolumn{3}{c}{Pancreas} & \multicolumn{3}{c}{Spleen} & \multicolumn{3}{c}{Stomach} & \multicolumn{3}{c}{\textbf{Mean}} \\
\cmidrule(lr){3-5}\cmidrule(lr){6-8}\cmidrule(lr){9-11}\cmidrule(lr){12-14}\cmidrule(lr){15-17}\cmidrule(lr){18-20}\cmidrule(lr){21-23}\cmidrule(lr){24-26}\cmidrule(lr){27-29}
 & \shortstack{Pretraining\\CTs} & Sen & Spe & BA & Sen & Spe & BA & Sen & Spe & BA & Sen & Spe & BA & Sen & Spe & BA & Sen & Spe & BA & Sen & Spe & BA & Sen & Spe & BA & Sen & Spe & BA \\
\midrule
\multicolumn{29}{l}{\emph{strict sensitivity and balanced accuracy}} \\
RADAR & \textbf{1.5M} & 33 & 93 & 63 & 22 & 94 & 58 & 52 & 91 & 72 & 42 & 83 & 62 & 30 & 94 & 62 & 34 & 90 & 62 & 51 & 84 & 68 & 30 & 92 & 61 & 37 & 90 & 64 \\
Merlin (retrained) & 127k & 21 & 84 & 53 & 11 & 97 & 54 & 44 & 87 & 65 & 24 & 87 & 56 & 30 & 94 & 62 & 41 & 86 & 64 & 45 & 90 & 68 & 15 & 92 & 54 & 29 & 90 & 59 \\
\textbf{Disease Foundation} & 127k & 42 & 91 & \textbf{66} & 40 & 86 & \textbf{63} & 64 & 94 & \textbf{79} & 55 & 81 & \textbf{68} & 35 & 96 & \textbf{65} & 45 & 90 & \textbf{68} & 54 & 91 & \textbf{73} & 28 & 96 & \textbf{62} & 45 & 91 & \textbf{68} \\
\midrule
\multicolumn{29}{l}{\emph{soft sensitivity and balanced accuracy}} \\
RADAR & \textbf{1.5M} & 39 & 93 & 66 & 23 & 94 & 59 & 52 & 91 & 72 & 48 & 83 & 65 & 40 & 94 & 67 & 51 & 90 & 71 & 60 & 84 & 72 & 32 & 92 & \textbf{62} & 43 & 90 & 67 \\
Merlin (retrained) & 127k & 29 & 84 & 57 & 12 & 97 & 54 & 44 & 87 & 65 & 32 & 87 & 60 & 41 & 94 & 68 & 57 & 86 & 72 & 47 & 90 & 69 & 16 & 92 & 54 & 35 & 90 & 62 \\
\textbf{Disease Foundation} & 127k & 45 & 91 & \textbf{68} & 41 & 86 & \textbf{64} & 64 & 94 & \textbf{79} & 59 & 81 & \textbf{70} & 43 & 96 & \textbf{69} & 59 & 90 & \textbf{74} & 64 & 91 & \textbf{77} & 28 & 96 & \textbf{62} & 50 & 91 & \textbf{71} \\
\midrule
\multicolumn{29}{l}{\emph{relaxed sensitivity and balanced accuracy}} \\
RADAR & \textbf{1.5M} & 44 & 93 & 68 & 23 & 94 & 59 & 52 & 91 & 72 & 53 & 83 & 68 & 49 & 94 & 72 & 68 & 90 & 79 & 69 & 84 & 77 & 33 & 92 & \textbf{63} & 49 & 90 & 70 \\
Merlin (retrained) & 127k & 37 & 84 & 61 & 13 & 97 & 55 & 44 & 87 & 65 & 41 & 87 & 64 & 52 & 94 & \textbf{73} & 73 & 86 & 79 & 50 & 90 & 70 & 17 & 92 & 54 & 41 & 90 & 65 \\
\textbf{Disease Foundation} & 127k & 49 & 91 & \textbf{70} & 43 & 86 & \textbf{64} & 64 & 94 & \textbf{79} & 62 & 81 & \textbf{72} & 51 & 96 & \textbf{73} & 73 & 90 & \textbf{81} & 73 & 91 & \textbf{82} & 28 & 96 & 62 & 55 & 91 & \textbf{73} \\
\bottomrule
\end{tabular*}
\end{table*}

\textbf{Fine-tuning dataset and models.} We adapted Disease Foundation for report generation. For comparison, we did the same with Merlin and RADAR, the best alternative VLM in \tableautorefname~\ref{tab:cancerverse_v2_organ_auroc}. These three foundation VLMs serve as vision encoders in report generation. Their output features are provided to an LLM, Qwen3-8B, which writes the report. We keep the vision encoders frozen and fine-tune the LLM on the Disease-Foundation-Set dataset, using LoRA adapters. Human-written radiology reports served as the ground truth in training.

\textbf{LLM input.} The LLM receives as input an image embedding extracted from the foundation models. In Disease Foundation, a small transformer module (2 transformer encoder layers, 8 attention heads, width 256, followed by a projection to 4096 dimensions) receives the Disease Foundation language-aligned 3D features and outputs a single vector that the LLM receives. The transformer is trained alongside the LLM. RADAR and Merlin already produce image embeddings that are fed to the LLM. We train the LLM per organ, generating one organ description at a time. Disease Foundation and RADAR image embeddings are also computed per organ, using a crop around each organ. However, Merlin produces one image embedding for the whole CT scan. Thus, Merlin gives the LLM the same image embedding for all organs, unlike Disease Foundation and RADAR. As reports are generated per organ, we concatenate these organ reports into one report per CT in evaluation. For testing, we used external validation on TestVerse.

Previous work showed that medical LLMs often struggle to interpret image embeddings: a vision encoder may perform well in disease detection, but the connected LLM may fail to detect these diseases \cite{bassi2025scaling}. To address this, we supplemented the image embeddings created by the vision encoder with a textual list of diseases predicted by the vision encoder \cite{bassi2025radgpt}. Each LLM prompt included the organ name, image embedding, and disease list. During training, we used the ground-truth disease list instead of the predicted list. During inference, we generated this disease list by applying disease detection thresholds to the vision encoder's outputs (e.g., Disease Foundation's disease-conditioned ranked pooling scores). We evaluated two threshold settings: (1) thresholds that maximize balanced accuracy on the validation set, calibrated separately for each disease; and (2) a higher-specificity setting that maximizes sensitivity while ensuring that at least 80\% of disease-free organs have no false positives for any disease. Thresholds were calibrated independently for each model on validation data (12\% of Disease-Foundation-Set) and kept fixed during testing. Since LLM training uses ground-truth disease lists rather than threshold-based predictions in training, we can evaluate different threshold settings without retraining the LLM.


\textbf{In report generation, Disease Foundation surpasses a VLM trained on 11 times more data (Tab.~\ref{tab:reportgen_judge}).} For models calibrated for maximum balanced accuracy, reports written by Disease Foundation surpassed the reports written by RADAR by +3.4 percentage points of relaxed balanced accuracy, and reports written by Merlin by +7.8 percentage points (Tab.~\ref{tab:reportgen_judge} and \S\ref{sec:eval_strategy}). For models calibrated for high specificity at the organ level, Disease Foundation surpassed RADAR by +0.4 percentage points of relaxed balanced accuracy (66.4\% vs.\ 66.1\%) and Merlin by +4.6 percentage points (61.8\%), with similar relaxed sensitivity to RADAR (36.1\% vs.\ 36.2\%) and similar specificity (96.7\% vs.\ 96.0\%).\footnote{High-specificity calibration, relaxed sensitivity / specificity / balanced accuracy (\%) per organ (adrenal glands, bladder, gallbladder, kidneys, liver, pancreas, spleen, stomach). Disease Foundation: 49/92/70, 16/99/57, 61/95/78, 29/97/63, 40/98/69, 40/98/69, 39/97/68, 15/99/57. RADAR: 45/93/69, 13/98/55, 45/97/71, 22/98/60, 52/98/75, 43/99/71, 59/86/73, 10/98/54. Merlin: 20/94/57, 8/97/53, 27/96/62, 19/97/58, 50/98/74, 34/97/66, 52/93/72, 7/99/53.}

Generated reports were evaluated for disease detection by an LLM-judge methodology: the LLM judge (Qwen3.6-35B-A3B) compared the radiologist's report to the generated report, and decided if diseases in the generated report were correct. So, we can calculate disease detection sensitivity (percentage of cases with a disease that were correctly detected), specificity (percentage of cases without a disease that were correctly not detected), and balanced accuracy (average between sensitivity and specificity). We computed 3 types of sensitivity (and balanced accuracy). Relaxed: we consider the generated report correct if it detects exactly the disease in the radiologist's report, or a more specific, or more general disease (e.g., we consider a generated report correct if it detects a liver lesion but the radiologist's report reports liver cancer). Strict: we consider only exact matches as correct (e.g., a report mentioning liver lesion is wrong if the radiologist's report says liver cancer). Soft: sensitivity gives a full score for exact matches and half score for more strict/general matches (\S\ref{sec:eval_strategy}).

\textbf{Disease Foundation also achieved the highest GREEN score \cite{ostmeier2024green}}. Besides our proposed strict/soft/relaxed sensitivity and balanced accuracy metrics, we also evaluate generated reports with the GREEN score. Under the high specificity calibration, Disease Foundation achieved 0.40 GREEN, RADAR achieved 0.38, and Merlin 0.36. For the best balanced accuracy calibration, Disease Foundation achieved 0.15 GREEN, RADAR 0.12, and Merlin 0.14. GREEN uses a fine-tuned LLM (GREEN-RadLlama2-7b) to compare each generated report with the radiologist's report: it counts the findings the two reports share (matched findings) and the clinically significant errors in six categories (a false finding, a missed finding, a wrong location, a wrong severity, a comparison not in the reference, and an omitted comparison). The score is matched / (matched + significant errors), from 0 (no agreement) to 1 (full agreement), averaged over CTs. GREEN favors the high-specificity calibration because it scores the whole report and penalizes a false finding as much as a missed one. However, most organs in the radiologist's reports are normal (``unremarkable''). Therefore, drops in specificity create significant errors in many normal organs. So, GREEN can penalize low specificity much more than low sensitivity. Disease Foundation achieved higher mean GREEN scores at both calibration points.

\section{Extended Methods}

\subsection{Training and Testing Speed}
\label{sec:speed}

\textbf{Does training a medical foundation model require enormous time and computation?} While several medical foundation models require enormous computational resources, Merlin \cite{blankemeier2026merlin} demonstrated that a state-of-the-art model can be trained in one week on a single GPU. Similarly, Disease Foundation required only one week: 4 days to extract disease descriptions from 127,000 reports using LLMs (16 RTX 6000 GPUs), and 3 days to train Disease Foundation for 100 epochs (1,000 mini-batches each) on a single GPU. Training Disease Foundation takes nearly as little time as training its MedFormer backbone for standard segmentation: 2.26 vs. 1.50 seconds per mini-batch (batch size of 2, with gradient accumulation and FP32). This result shows that training by learning segmentation from reports is efficient in terms of data and computation.

\textbf{Fast prompting is needed for general disease detection.} For general disease detection, Disease Foundation must efficiently prompt many diseases per image without substantially increasing inference time. To this end, the heavier Disease Foundation encoder and decoder run only once per image, and only two lightweight prompting layers are rerun per prompt: a prompting 1x1x1 convolutional layer on top of the decoder and a disease-conditioned ranked pooling layer (\figureautorefname~\ref{fig:model}). In contrast, VoxTell introduces text prompts early in the decoder, requiring a full decoder pass per prompt. Therefore, Disease Foundation's inference time remains nearly constant as the number of prompts increases, while VoxTell's inference time grows linearly, reaching 20 minutes for 1,024 prompts per CT, versus 18 seconds for Disease Foundation (\figureautorefname~\ref{fig:infer_time}).

\subsection{Training Details}
\label{sec:training_appendix}

\textbf{Disease Foundation Pretraining} took 100 epochs of 1,000 mini-batches of 2 samples. We used the AdamW optimizer ($\beta_1$=0.9, $\beta_2$=0.999, $\varepsilon$=10$^{-8}$). Initial learning rate was $10^{-4}$, following a polynomial decay (power 0.9). We used gradient norm clipping (norm 1.0). Training used cropping centered on organs, guided by organ masks. Crops had size 128$^3$, with 1mm isotropic voxel spacing. If a crop did not fit the whole target organ, its resolution was reduced for the organ to fit, keeping the crop size 128$^3$. HU values were clipped between -991 and 500, and normalized per volume (subtracted by mean, divided by standard deviation). Augmentation included random rotations (up to $\pm 30^\circ$), shearing ($\pm 0.05$), brightness changes (multiplicative factor $0.7$--$1.3$; additive Gaussian offset, $\sigma=0.1$), contrast adjustment ($0.7$--$1.3$), gamma correction ($0.7$--$1.5$), Gaussian blur ($\sigma=0.5$--$1.5$ voxels), and Gaussian noise ($\sigma=0$--$0.2$), following the MedFormer augmentation recipe \cite{gao2022medformer}.


\textbf{Disease Foundation language prompting.} For each training crop, we prompted all diseases described in the report for the organ in the crop. We also prompted all SNOMED and RadLex codes mapped to the diseases (or general findings) in that organ. We sampled and prompted up to eight broader parent terms from each of SNOMED and RadLex. Besides prompting the diseases and attributes present, we need to prompt negatives: diseases and attributes absent from the cropped organ. Separately for names, SNOMED, and RadLex, we selected up to 64 negative prompts: 24 negatives sampled randomly and uniformly across all eligible negatives for the cropped organ, 24 negatives sampled with weights proportional to their frequency in the organ’s training reports, and 16 negatives sampled from a hard-negative memory. This memory stored an EMA of the model’s predicted presence probability for negative terms (decay 0.9). Hard negatives were sampled with weights proportional to their squared EMA scores, so terms receiving consistently high false-positive scores were sampled more often. We excluded from negatives the positive (reported) terms and their related terms, including SNOMED and RadLex parents, descendants, and synonyms. 


\textbf{Baseline pretraining.} We tested state-of-the-art vision language models using their published weights, but we also include experiments training these baseline models in our datasets. CLIP-based vision-language models prefer larger batch sizes. Thus, we do not use the same training scheme used for Disease Foundation (small batch size) for the CLIP-based baselines. Instead, we train them with training schemes following their original released codes (large batch sizes).

\textbf{Fine-tuning for segmentation.} For fine-tuning, a 1x1x1 convolutional layer with sigmoid activation was placed on top of the pre-trained backbone model. We fine-tuned the models on KiTS and PANORAMA (merged) using organ and lesion masks with standard segmentation losses (cross-entropy and Dice loss). The entire models were fine-tuned. Fine-tuning used $128^3$ crops, batch size of 2, and AdamW ($\beta_1=0.9$, $\beta_2=0.999$, $\epsilon=10^{-5}$, weight decay $0.05$), with a learning rate of $10^{-4}$, five epochs of exponential warm-up, and polynomial decay with power $0.9$. Image preprocessing and data augmentation followed MedFormer \cite{gao2022medformer}. Full-data fine-tuning ran for 50 epochs of 1,000 iterations each. Few-shot runs trained for up to 20 epochs, with two warm-up epochs, and early stopping after five epochs without validation improvement (to reduce overfitting). Hold out validation was a random split (10\%) from the training hospitals.

\textbf{Fine-tuning for classification.} For encoder-only foundation models (e.g., Merlin), we attached a classification head to the encoder output. The head includes a 1×1×1 convolution, a single four-head transformer block with an MLP hidden dimension of 320, global average pooling, and a linear layer producing one classification logit. For encoder-decoder foundation models (e.g., Disease Foundation), we attached a classification head to the final \textit{decoder} features. This head included 3 MedFormer downsampling blocks (convolutional), a Transformer block, global average pooling, and a linear layer producing a single binary classification logit. We trained with binary cross-entropy loss, with crop-level classification targets. Training used $128^3$ crops, an effective batch size of 2, and AdamW ($\beta_1=0.9$, $\beta_2=0.999$, $\epsilon=10^{-5}$, weight decay $0.05$). A learning rate of $10^{-5}$ was used in full-model fine-tuning, and $10^{-4}$ when fine-tuning only trained the classifier head. Training used five epochs of exponential warm-up, and polynomial learning rate decay with power $0.9$. Full-data fine-tuning ran for 50 epochs of 1,000 optimizer updates each. Few-shot runs trained for up to 20 epochs, with two warm-up epochs and early stopping after five epochs without improvement in an internal validation set.



\textbf{Fine-tuning for report generation.} We fine-tuned for report generation on Disease-Foundation-Set, using next token prediction with teacher forcing. We attached an LLM to the output of the foundation VLMs (Disease Foundation, RADAR, or Merlin). During fine-tuning, we kept the foundation VLM (acting as vision encoder) frozen, and train only the LLM. We fine-tuned for up to 10 epochs, with learning rate of 2e-4 decaying to 2e-5, using standard next-token prediction with teacher forcing. We train LoRA adapters (rank 16, alpha 32, on all attention and MLP layers) and a linear projection of the image embedding produced by the vision encoder. We use early stopping with a patience of 3 epochs on an internal validation set (12\% of the data).

\subsection{Backbone Architectures}

Disease Foundation can accept any architecture that produces high-resolution features as its backbone. We used MedFormer \cite{gao2022medformer}, a U-Net-inspired encoder-decoder architecture combining convolutions and transformers~\cite{gao2022medformer}. Models Genesis share the MedFormer backbone, with different pretraining. SuPreM~\cite{li2024well} and nnU-Net~\cite{isensee2021nnunet} use 3D convolutional U-Nets, while nnFoundation~\cite{harsy2026nnfoundation} uses a large residual-encoder U-Net (ResEnc-L). RADAR~\cite{zhang2026expert} combines a 3D convolutional U-Net with organ-specific attention pooling and a BERT text encoder. Merlin~\cite{blankemeier2026merlin} pairs a 3D ResNet-152 image encoder with Clinical Longformer. CT-CLIP~\cite{hamamci2024ctclip} combines a CT-ViT encoder, using separate spatial and inter-slice attention, with CXR-BERT. fVLM~\cite{shui2025large} uses a ViT-Base image encoder and a BERT text encoder. HLIP~\cite{zhao2025towards} combines ViT-Base with hierarchical within-slice and across-slice attention and CXR-BERT. SPECTRE~\cite{claessens2026scaling} uses a ViT-Large image encoder with local-window attention and a scan-level transformer, paired with Qwen3-Embedding-0.6B. Finally, VoxTell~\cite{rokuss2026voxtell} combines a 3D residual convolutional encoder, frozen Qwen3-Embedding-4B text embeddings, a transformer prompt decoder, and a convolutional image decoder that integrates text at multiple resolutions.

\subsection{Evaluation Strategy}
\label{sec:eval_strategy}


\textbf{Direct inference.} We evaluated disease detection using Disease Foundation's disease presence probability outputs, trained by the presence and location loss. They are created by the disease conditioned ranked pooling layer applied over Disease Foundation's disease segmentation output. We prompted the same diseases in positives (test scans with that disease) and negatives (test scans without the disease). For each test CT, we prompted all diseases that each organ could have in the whole dataset. For standardization, diseases were grouped by SNOMED code, and we prompted the most common name associated to that SNOMED. For each disease, positives are all test scans with the disease's SNOMED code and high certainty for that disease expressed in the radiology report. Negatives are all other test scans including the same organ but not including the disease (even if uncertain) nor its SNOMED ancestors, descendants, or synonyms. We computed AUC per disease, macro averaged the per-disease AUC within each organ, and averaged this per-organ AUC across organs. This averaging choice may create results lower than micro-averaging, since it gives more weight to rarer diseases than micro-averaging. For baselines, we used their standard direct inference outputs, which are based on contrastive text-image similarity. They were prompted the same diseases as Disease Foundation. Their prompt templates were ``\{organ\}: \{disease\}'' vs ``\{organ\}: unremarkable''. For RADAR, prompts were translated to Chinese, as suggested by their authors.

\textbf{Segmentation and Classification.} We thresholded segmentation probabilities at 0.5 for calculating segmentation Dice. For direct inference in segmentation (\tableautorefname~\ref{tab:tumor_seg}), Disease Foundation and VoxTell~\cite{rokuss2026voxtell} were prompted with ``lesion''. In classification, we compared predicted disease probabilities to the ground-truth labels.

\textbf{Report Generation.} Multiple metrics can be used to evaluate LLM-generated text, such as BLEU or ROUGE. However, previous works advise against relying on these metrics for evaluating report generation \cite{bassi2025radgpt,ostmeier2024green}. They show that most of these usual LLM evaluation metrics mainly focus on evaluating whether generated reports match the style of the ground-truth radiologist reports. They do not focus on the diagnostic correctness of generated reports. Therefore, reports that look like human-written reports but have wrong diagnoses can score well. In chest X-ray report generation, text-similarity and LLM-based metrics also agree poorly \citep{zhang2025automated}. Thus, we evaluate our generated reports with standard diagnostic metrics: sensitivity and specificity for disease detection. We follow the evaluation procedure proposed in \cite{bassi2025radgpt}: generate reports, an LLM (zero-shot Qwen 3.8 35B AWQ \cite{yang2025qwen3}) reads the reports to extract the diagnoses (diseases) they mention, and these diagnoses are compared to those in the ground-truth reports to calculate diagnostic sensitivity and specificity. This extraction was validated to achieve 94.16\% F1-score in extracting diagnoses from reports (\S\ref{sec:llm}).

Here, we extend this evaluation strategy. Generated reports may describe a finding at a different level of detail than the ground-truth report. For example, a generated report may say ``bladder lesion'' when the ground truth says ``bladder cancer'', or vice versa. We propose different sensitivity metrics that differ in how they score such cases. Specifically, our LLM judge (Qwen3.6-35B-A3B) reads the generated report, the ground-truth report and the list of ground-truth diseases for each organ. For each ground-truth disease, the judge determines whether the generated report describes it exactly (e.g., both reports say bladder cancer), more specifically (e.g., the generated report names the type of bladder cancer), more generally (e.g., the generated report says bladder lesion), or not at all (e.g., the generated report says the bladder is normal). We then compute three sensitivity metrics based on how these matches are scored: \textit{strict} gives credit only for exact matches; \textit{soft} gives full credit (1) for exact matches and half credit (0.5) for more specific or more general matches; and \textit{relaxed} gives full credit for all three types of matches. Missing diseases receive no credit (0) in all three metrics. The judge also lists every finding the generated report claims and marks whether the ground truth supports it. Any unsupported claim of a disease counts as a full false positive for specificity. In evaluating specificity for a disease, as in direct inference, negatives are all other test scans including the disease's organ but not including the disease (even if uncertain) nor its SNOMED ancestors, descendants, or synonyms. We also computed the standard GREEN score~\cite{ostmeier2024green} for the generated reports, with its official code and model, which compares each whole report with the ground-truth report.





\subsection{Statistical Analyses}
\label{statistical}

Score gaps between top models are often not statistically significant \citep{lubonja2025auditing}, so we test our main comparisons. We compared Disease Foundation with the strongest baseline for each of our tables and reported the resulting p values in \tableautorefname~\ref{tab:main50_paired_statistics}. We used two-sided paired permutation tests with 1,000 permutations. The minimum attainable two-sided $p$-value was $2/1001 \approx 0.002$.

\begin{table}[t]
\centering\scriptsize
\setlength{\tabcolsep}{2pt}
\caption{\textbf{Disease Foundation significantly surpasses the best baseline ($p<0.05$) in all our tables, except for downstream classification.} In downstream classification, Disease Foundation performs better than the best baseline, RADAR, but $p>0.05$. Notably, RADAR is trained on 11 times more data than Disease Foundation. RADAR was significantly surpassed by Disease Foundation in direct inference and report generation. This table shows paired permutation tests comparing Disease Foundation to the strongest displayed baseline in each of our tables. All $p$-values are raw, two-sided and selection-unadjusted (1,000 resamples). Bold marks $p<0.05$. In comparisons to RADAR, we ignore the prostate as RADAR was not trained for it. This may cause slight differences in the metrics for our model here and in other tables, where we averaged over all organs for our model.}
\begin{tabular*}{\columnwidth}{@{\extracolsep{\fill}}llcccc@{}}
\toprule
Metric & Best baseline & Disease F. & Baseline & $\Delta$ (pp) & $p$ \\
\midrule
\multicolumn{6}{l}{\emph{Main: CancerVerse public models (Tab.~\ref{tab:cancerverse_v2_organ_auroc})}} \\
Mean AUC & RADAR & 78.0 & 75.2 & +2.9 & \textbf{0.0020} \\
\midrule
\multicolumn{6}{l}{\emph{Main: ablations (Tab.~\ref{tab:ablations})}} \\
Mean AUC & No attribute & 78.1 & 71.7 & +6.4 & \textbf{0.0020} \\
\midrule
\multicolumn{6}{l}{\emph{Main: Merlin Plus (Tab.~\ref{tab:merlin_plus_organ_auroc})}} \\
Mean AUC & HLIP & 78.6 & 64.6 & +14.0 & \textbf{0.0020} \\
\midrule
\multicolumn{6}{l}{\emph{Main: direct inference segmentation (Tab.~\ref{tab:tumor_seg})}} \\
Mean AUC & VoxTell & 78.1 & 67.0 & +11.1 & \textbf{0.0020} \\
Mean Dice & VoxTell & 30.0 & 19.0 & +11.0 & \textbf{0.0020} \\
Mean HIT10 & VoxTell & 55.4 & 35.4 & +20.0 & \textbf{0.0020} \\
\midrule
\multicolumn{6}{l}{\emph{Appendix: direct inference chest (Fig.~\ref{fig:auc_chest})}} \\
Mean AUC & HLIP & 75.7 & 69.9 & +5.9 & \textbf{0.0020} \\
\midrule
\multicolumn{6}{l}{\emph{Appendix: downstream segmentation (Tab.~\ref{tab:down_seg})}} \\
Mean Dice & nnFoundation & 44.9 & 41.3 & +3.6 & \textbf{0.0020} \\
\midrule
\multicolumn{6}{l}{\emph{Appendix: downstream classification (Tab.~\ref{tab:classification_pancreatic_tumor_ecoast})}} \\
10-shot AUC & RADAR & 93.8 & 92.0 & +1.7 & 0.7073 \\
30-shot AUC & RADAR & 94.0 & 92.9 & +1.0 & 0.7812 \\
100-shot AUC & RADAR & 94.6 & 93.6 & +1.0 & 0.7672 \\
Full-data AUC & RADAR & 94.7 & 93.4 & +1.3 & 0.7073 \\
\midrule
\multicolumn{6}{l}{\emph{Appendix: downstream report generation (Tab.~\ref{tab:reportgen_judge})}} \\
Mean sensitivity, strict & RADAR & 45.2 & 36.9 & +8.3 & \textbf{0.0020} \\
Mean sensitivity, soft & RADAR & 50.3 & 43.0 & +7.4 & \textbf{0.0020} \\
Mean sensitivity, relaxed & RADAR & 55.4 & 49.0 & +6.4 & \textbf{0.0020} \\
Mean specificity & RADAR & 90.7 & 90.3 & +0.4 & \textbf{0.0020} \\
Mean BA, strict & RADAR & 68.0 & 63.6 & +4.4 & \textbf{0.0020} \\
Mean BA, soft & RADAR & 70.5 & 66.6 & +3.9 & \textbf{0.0020} \\
Mean BA, relaxed & RADAR & 73.1 & 69.6 & +3.4 & \textbf{0.0020} \\
GREEN ($\times$100) & Merlin & 15.0 & 13.7 & +1.3 & \textbf{0.0020} \\
\bottomrule
\end{tabular*}
\label{tab:main50_paired_statistics}
\end{table}


\subsection{Estimating the Reported Volume Range}
\label{sec:supp_volume_ranges}


Radiology reports describe the size of a disease in different ways, including a volume, diameters, a caliber, a wall thickness, or a length. Or mixtures of these measurements. Sometimes, one measurement is available but another is not. For each reported disease, we turn reported measurements into a range of plausible disease volumes, $[V_{r0},V_{r1}]$. The Extent Loss is zero when the segmented volume falls inside this range. Some cases also use the size of the organ that contains the disease, measured from the organ's segmentation mask: its volume $V_o$, its surface area $A_o$, and its length $\ell_o$ (the distance between its two farthest points).

Some measurements give a single estimated volume, $\hat V$, instead of a range. To allow for small errors in the report and in our volume estimate, we accept volumes within 10\% of $\hat V$:
\begin{equation}
[V_{r0},V_{r1}] = [0.9\,\hat V,\ 1.1\,\hat V].
\label{eq:point_tolerance}
\end{equation}

\paragraph{Reported volume.} Sometimes the report directly states a volume, such as ``a 12 mL collection''. We use it as $\hat V$, with the 10\% tolerance of Eq.~\ref{eq:point_tolerance}. If the report gives a range, such as ``10 to 15 mL'', we use that range. If the report gives only a maximum, such as ``less than 5 mL'', the volume can be anything from zero up to that value:
\begin{equation}
[V_{r0},V_{r1}] = [0.9V,\,1.1V],\ \ [V_{\text{low}},\,V_{\text{high}}],\ \ \text{or}\ \ [0,\,V].
\end{equation}

\paragraph{Diameters.} Round diseases, such as nodules, cysts, or masses, are usually described by one to three diameters, such as ``a $2 \times 3$ cm mass''. We estimate the disease volume as an ellipsoid with these diameters ($d_1,d_2,d_3$). If only one diameter is reported, we use the sphere volume ($d_1=d_2=d_3$). If two are reported, we set the third to their average ($d_3=(d_2+d_1)/2$). If three are reported, we use the 3 ($d_1,d_2,d_3$). The ellipsoid volume is $\hat V$, with the 10\% tolerance:
\begin{equation}
\begin{aligned}
\hat V &= \tfrac{\pi}{6}\, d_1 d_2 d_3\\
[V_{r0},V_{r1}] &= [0.9\,\hat V,\ 1.1\,\hat V].
\end{aligned}
\end{equation}

\paragraph{Diameters and length.} Some elongated diseases are described by widths and a length. Here $a$ and $b$ are the widths ($a=b$ if only one is given), and $L$ is the length. We then estimate the disease volume as the range between an ellipsoid and a cylinder of these sizes:
\begin{equation}
\begin{aligned}
[V_{r0},V_{r1}] &= \big[\tfrac{2}{3} A_c L,\ A_c L\big],\\
A_c &= \tfrac{\pi}{4}\, a b.
\end{aligned}
\end{equation}
Here $A_c$ is the estimated area of the disease's cross-section, and $A_c L$ is the cylinder volume.

\begin{figure*}[t]
    \centering
    \includegraphics[width=1\linewidth]{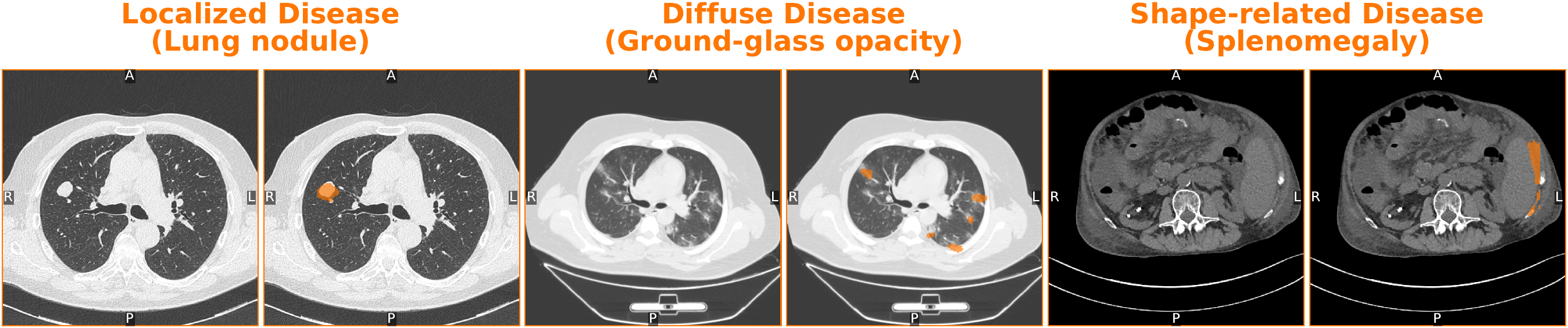}
    \caption{\textbf{Disease Foundation detects localized diseases, diffuse diseases, and even shape-related diseases.} The figure shows examples of the segmentation outputs of Disease Foundation for different types of diseases. Disease Foundation did not train with segmentation masks for these diseases, it trained only with their radiology reports. Some diseases are localized and well delineated (e.g., lung nodule in the left), being classical segmentation targets; some are diffuse, covering diverse parts of an organ (e.g., diffuse lung ground grass opacity in the middle), having less clear segmentation borders; others may not present as a clear abnormal region, but they are related to the shape of an organ (e.g., enlarged spleen in the right), not being segmentable in the traditional sense. Disease foundation can detect all these disease types, not only localized diseases (\figureautorefname~\ref{fig:radar}). Analyzing its masks, we notice that diffuse diseases can be segmented, although the segmentation does not necessarily cover the entire disease. Exemplifying shape-related diseases, we show a Disease Foundation segmentation of splenomegaly (enlarged spleen). When detecting enlarged spleens, Disease Foundation consistently segments a mask along the spleen's external surface. The mask's length strongly correlates with spleen length (Pearson r=0.79 on TestVerse), suggesting that the model uses this segmentation to estimate spleen length and detect when it is enlarged. In radiology reports, splenomegaly is often described by a single length measurement. For these cases, our extent loss requires a minimum segmentation volume equivalent to a thin cylinder of that length. Although the loss only constrains segmentation volume, the model learned to produce a segmentation whose length reflects the actual spleen length, enabling the detection of abnormally long spleens.
    }
    \label{fig:examples_different_diseases}
\end{figure*}

\paragraph{Caliber.} Tubular structures, such as a dilated bile duct or vessel, are described by their caliber, \ie, their width. We estimate the disease volume as the volume of a cylinder with that width. If the report also gives the length $L$ of the affected segment, the cylinder volume is $\hat V = A_c L$, with the 10\% tolerance. If not, we assume that the segment is at least 10 mm long, and at most twice the length of the organ, $2\ell_o$:
\begin{equation}
[V_{r0},V_{r1}] =
\begin{cases}
[0.9 A_c L,\ 1.1 A_c L], & \text{length reported},\\
[10 A_c,\ 2 \ell_o A_c], & \text{otherwise}.
\end{cases}
\end{equation}

\paragraph{Caliber and wall thickness.} When a report gives both the caliber of a tubular structure and its wall thickness, we estimate the wall volume, excluding the hollow interior. We treat the reported caliber as the inner diameter. Let $a$ and $b$ be the inner cross-sectional diameters ($a=b$ when only one is reported), and $T$ the wall thickness. The outer diameters are therefore $a+2T$ and $b+2T$. Subtracting the inner cross-sectional area from the outer area gives the wall area:
\begin{equation}
A_w = \frac{\pi}{4}\big[(a+2T)(b+2T)-ab\big].
\end{equation}
If the disease length $L$ is reported, the estimated wall volume is $A_wL$, with the same 10\% tolerance used above. Otherwise, we use the same length bounds as for caliber alone, giving a volume range of $[10A_w,\,2\ell_o A_w]$.

\paragraph{Wall thickness.} Many diseases are described only by a thickened wall, such as ``bowel wall thickening of 8 mm''. The disease volume is then estimated by a layer of thickness $T$ over part of the organ's surface, but the report rarely says how much of it. So the volume is $T$ times the affected area. At most, the whole organ surface $A_o$ is affected. For the smallest plausible area, $\alpha$, we use $L^2/10$ if the report gives the length $L$ of the thickened part, and otherwise $1\%$ of the organ surface (but at least 100 mm$^2$):
\begin{equation}
\begin{aligned}
[V_{r0},V_{r1}] &= \big[T \min(A_o,\alpha),\ T A_o\big],\\
\alpha &= L^2/10 \ \ \text{or}\ \ \max(A_o/100,\, 100).
\end{aligned}
\end{equation}

\paragraph{Length only.} Sometimes the report gives only a length, such as ``a 3 cm area of scarring''. This says little about the volume. We then accept a wide volume range, from a thin line (a cylinder of length $L$ and 1 mm diameter) up to the whole organ:
\begin{equation}
[V_{r0},V_{r1}] = \big[\tfrac{\pi}{4} L,\ V_o\big].
\end{equation}

\paragraph{Several instances.} A report may describe several instances of the same disease in one organ, such as ``three cysts measuring 1, 2, and 3 cm''. All of them belong to the same segmentation mask. So we estimate a volume range for each instance $i$ with the rules above, and add them up:
\begin{equation}
[V_{r0},V_{r1}] = \Big[\textstyle\sum_i V_{r0}^{(i)},\ \sum_i V_{r1}^{(i)}\Big].
\end{equation}

The rules above use priors only for dimensions the report leaves out, such as the length of a dilated duct or the extent of a thickened wall. If a disease has no measurement at all, only a qualitative description (\eg, ``a large mass''), or a measurement of a type not listed above, we do not apply the Extent Loss to it. However, unmeasured diseases are still supervised by the presence and location loss and attribute loss.

\section{Extended Discussion}


\textbf{Detection vs. Segmentation.} The main goal of Disease Foundation is disease detection, but we pretrain for disease segmentation. That is because segmentation training is localized and precise, hinders shortcut learning, and enables better performance than directly training a classifier for disease detection \cite{hooper2023case,bassi2025scaling}. In Disease Foundation, our losses turn disease descriptions in reports into localized, voxel-level segmentation training signals. This large-scale report-supervised segmentation pretraining achieves better disease detection than classification and alternative foundation models. However, report-supervised segmentation does not replace mask-supervised training when accurate disease delineation is the main objective. Disease Foundation achieves strong disease detection performance zero-shot or with very few fine-tuning samples (\tableautorefname~\ref{tab:classification_pancreatic_tumor_ecoast}), but accurate delineation benefits from more fine-tuning on segmentation masks (\figureautorefname~\ref{fig:few_shot}). Other foundation segmentation models also needed task-specific fine-tuning to delineate pancreatic tumors accurately \citep{aktas2026multicenter}. Still, in our experiments, Disease Foundation required up to 10 times fewer masks to surpass the Dice score of a model trained from scratch. Therefore, report-supervised segmentation supports strong zero-shot and few-shot disease detection while substantially reducing the mask annotations needed for accurate delineation.

\textbf{Can we segment all diseases?} Disease Foundation pretraining is based on report-supervised disease segmentation, but not all diseases are well localized and can be precisely delineated. However, most of these diseases do have signs and signs in images, which Disease Foundation can segment and use as a basis for disease detection. Here, we analyze performances and segmentation masks on different disease types. We can loosely group diseases as localized abnormalities, diffuse abnormalities, changes in organ shape, and diseases without signs inside organs. These categories can overlap. Disease Foundation can detect localized, diffuse, and shape-related diseases. Their segmentations are exemplified in \figureautorefname~\ref{fig:examples_different_diseases}.

\textit{Localized diseases} produce abnormalities that can be localized to specific regions of an image. These diseases include classical segmentation targets, such as cancer. Localized diseases may be very challenging to detect, especially when small. Disease Foundation is advantageous for detecting localized diseases, as expected given its segmentation-based pretraining. In \figureautorefname~\ref{fig:auc_chest}, Disease Foundation is compared to state-of-the-art VLMs, all trained on CT-RATE (using only reports). The biggest advantage of Disease Foundation over these other VLMs is in the detection of lung metastasis, adenocarcinoma, and embolism. These are localized diseases.

\textit{Diffuse diseases} often affect large or multiple regions of an organ, without clear boundaries. An example is diffuse ground-glass opacity in the lungs. Although these abnormalities can be difficult to delineate precisely, their segmentation can still support disease detection. A challenge for Disease Foundation, which learns disease segmentation from reports, is that diffuse diseases are often described without measurements in radiology reports. This limits the supervision provided by our extent loss. However, our presence and location loss can still supervise disease detection and rough location. Because this loss does not require correct disease extension, the resulting segmentation masks may be incomplete even when detection is accurate. Yet, Disease Foundation outperformed alternative VLMs, including those trained on substantially more data, in detecting several diseases that can be diffuse, such as cholecystitis and chronic pancreatitis (\figureautorefname~\ref{fig:radar}). In summary, even though diffuse diseases usually miss extents in reports, learning disease segmentation from reports is still effective for detecting them.

\textit{Changes in organ shape} can be important findings. As we defined in the introduction, Disease Foundation is trained to detect any organ abnormality mentioned in a report for the 10 organs we studied (and the lungs in the appendix). Therefore, abnormal organ shapes are included: organ enlargement and reduction (atrophy). On the detection of this type of abnormality, Disease Foundation can match RADAR, a model trained on 11 times more data: Disease Foundation outperformed RADAR on 8 of 14 evaluated abnormalities in this category\footnote{adrenal enlargement, adrenal thickening, bladder distension, bladder diverticulum, esophageal dilation, gallbladder hydrops, kidney atrophy, liver atrophy, liver contour irregularity, hepatomegaly, liver hypertrophy, pancreatic atrophy, splenomegaly, and gastric distension, results are in \figureautorefname~\ref{fig:radar_testverse}.}, but RADAR achieved a slightly higher mean AUC (74.8\% vs. 73.1\%). Our loss functions do not require the model to segment the entire organ in shape-related diseases. Instead, our extent loss more generically adapts to the type of measurement in radiology reports. For instance, splenomegaly (enlarged spleen) is usually reported with a single length measurement. In such cases, our extent loss requires the model to segment at least the volume of a thin line matching the reported length. Interestingly, the model learned to segment splenomegaly as a mask along the spleen's outer surface (\figureautorefname~\ref{fig:examples_different_diseases}). The length of this mask is highly correlated to the spleen's length (Pearson r=0.79 on the TestVerse test set). Therefore, these segmentations may enable the model to roughly measure the spleen and detect enlarged spleens.

\textit{Diseases without signs inside organs.} Disease Foundation, like other VLMs such as RADAR, is trained per-organ, leveraging organ segmentation masks as an additional source of supervision. Our current model focuses on abnormalities within the 10 evaluated organs. However, the Disease Foundation method can be extended to additional organs when sufficiently accurate organ masks can be created for them. Abnormalities outside organs, such as ascites and peritoneal carcinomatosis, are not directly covered by the current training approach and would require extending supervision beyond organ masks. Diseases that do not produce any sign visible in CT or that do not appear in radiology reports are also not covered in this work.

This paper presents a pretraining methodology for creating medical foundation models. Our experiments are thus demonstrative of the benefits of this methodology over current VLMs. Even though we evaluate Disease Foundation on several external hospitals, large-scale prospective validation and reader studies are needed before real-world clinical deployment.




\end{document}